\PassOptionsToPackage{table,dvipsnames}{xcolor}
\RequirePackage{amsmath,amssymb}
\documentclass[]{fairmeta}

\ifdefined\pdftexrevision
  \ifnum\pdftexrevision<24 \fi
\fi

\makeatletter
\providecommand\@LN@col[1]{}
\providecommand\@LN[2]{}
\makeatother

\usepackage{tikz}
\usetikzlibrary{arrows.meta,calc,fit,positioning,shapes.geometric}
\usepackage{colortbl}
\usepackage{environ}

\newcommand{\Ourname}{Kinvas-WAM}
\newcommand{\mypara}[1]{\noindent\textbf{#1.}}

\definecolor{groupgray}{gray}{0.95}
\definecolor{kvours}{HTML}{0072B2}
\definecolor{kvbase}{HTML}{E69F00}
\definecolor{kvact}{HTML}{CC79A7}
\definecolor{kvref}{HTML}{8C939B}

\let\cite\citep

\newcommand{\kvcolumnfloatwidth}{0.6\textwidth}
\makeatletter
\if@twocolumn\else
  \let\kv@figure\figure \let\kv@endfigure\endfigure
  \renewenvironment{figure}[1][tbp]{\kv@figure[#1]\centering\begin{minipage}{\kvcolumnfloatwidth}}{\end{minipage}\kv@endfigure}
  \let\kv@table\table \let\kv@endtable\endtable
  \renewenvironment{table}[1][tbp]{\kv@table[#1]\centering\begin{minipage}{\kvcolumnfloatwidth}}{\end{minipage}\kv@endtable}
\fi
\makeatother

\let\KVfairmetaabstract\abstract
\RenewEnviron{abstract}{\global\let\KVabstractbody\BODY}

\title{Kinvas: Grounding World Action Models with Kinematic Canvases}

\author[1,2,3,*]{Weirong~Chen}
\author[1]{Duncan~Frost}
\author[1]{Henry~\mbox{Howard-Jenkins}}
\author[1]{Stefan~Popov}
\author[1]{Oscar~Ma\~{n}as}
\author[1]{Hauke~Strasdat}
\author[1,2]{Hanzhi~Chen}
\author[1]{Lingni~Ma}
\author[2,3]{Daniel~Cremers}
\author[1]{Jakob~Julian~Engel}
\author[1]{Yawar~Siddiqui}

\affiliation[1]{Meta Reality Labs Research}
\affiliation[2]{Technical University of Munich}
\affiliation[3]{Munich Center for Machine Learning \\ \textsuperscript{*}Work done at Meta}

\date{December 21, 2026}
\correspondence{\email{weirong.chen@tum.de}, \email{yawarnihal@gmail.com}}
\metadata[Project Page]{\url{https://wrchen530.github.io/kinvas/}}

\hypersetup{
  pdftitle={Kinvas: Grounding World Action Models with Kinematic Canvases},
  pdfauthor={Weirong Chen, Duncan Frost, Henry Howard-Jenkins, Stefan Popov, Oscar Ma\~{n}as, Hauke Strasdat, Hanzhi Chen, Lingni Ma, Daniel Cremers, Jakob Julian Engel, Yawar Siddiqui}
}

\begin{document}

\begingroup\renewcommand{\vspace}[1]{}\begin{abstract}
World action models (WAMs) predict future observations alongside the actions that induce them, yet they typically learn joint-to-pixel mappings purely from appearance without explicit 3D spatial grounding. 
A robot, however, already knows its own kinematics, and its camera parameters can be readily calibrated. 
We introduce Kinvas-WAM, which exploits this self-knowledge by rendering the robot's geometry and camera viewing rays into image space as a kinematic canvas, predicted jointly with future observations and actions.
This canvas bridges action and observation spaces: predicting the wrist-camera canvas visually draws the action in pixels, while decoupling active robot motion from passive scene dynamics. 
We further introduce agent-centric foveation, dynamically cropping static views around the end-effector to concentrate visual attention on interaction regions. 
Across different benchmarks, Kinvas-WAM consistently improves over an RGB-only baseline, and is competitive with the state-of-the-art policies.
\end{abstract}
\vspace{-1em}
\endgroup
\KVfairmetaabstract{\KVabstractbody}

\maketitle

\begingroup\renewcommand{\vspace}[1]{}\vspace{-3em}
\begin{center}
\includegraphics[width=0.99\linewidth]{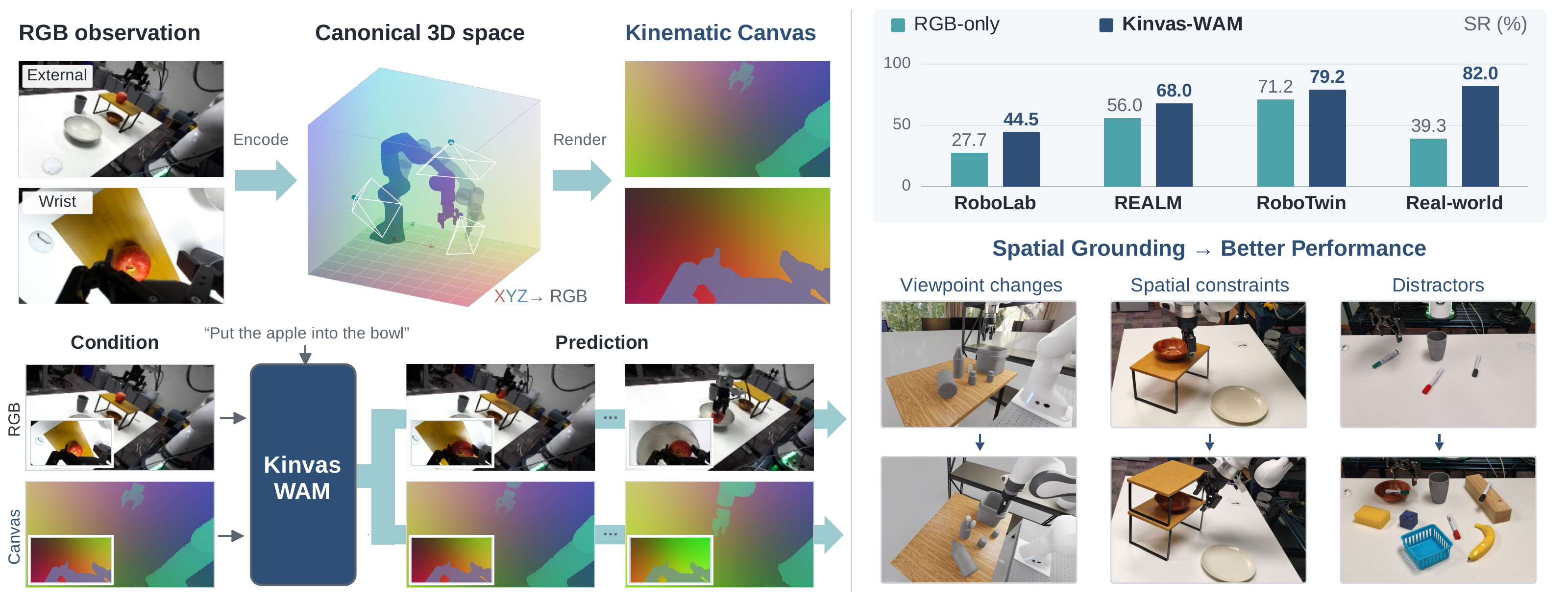}
\end{center}
\vspace{-2em}
\captionof{figure}{\textbf{Kinematic Canvas (Kinvas).}
From multi-view camera calibration and robot proprioception, \Ourname{} encodes the robot's kinematics in a shared canonical 3D space and renders it as a pixel-aligned kinematic canvas for each view. Jointly predicting these canvases with the future video and actions improves policy success rate across both simulation and real-world benchmarks.
}
\vspace{1em}
\label{fig:teaser}
\endgroup

\section{Introduction}
\label{sec:intro}

A world action model (WAM) predicts future observations alongside the actions that produce them, anticipating the outcome of an action before executing it. To do so, it must connect low-level joint commands to visual changes: how the robot's body moves in each camera view, and how that motion alters the scene. Current WAMs learn this link from appearance alone. While they leverage strong priors from monocular video generation~\cite{wan2025wan}, they lack explicit knowledge of camera geometry or 3D robot kinematics. Consequently, generated videos often conflict across viewpoints or fall out of sync with the predicted actions, degrading action accuracy and downstream task success~\cite{wang2026mvista}.

\begin{figure*}[t]
    \centering
    \includegraphics[width=\linewidth]{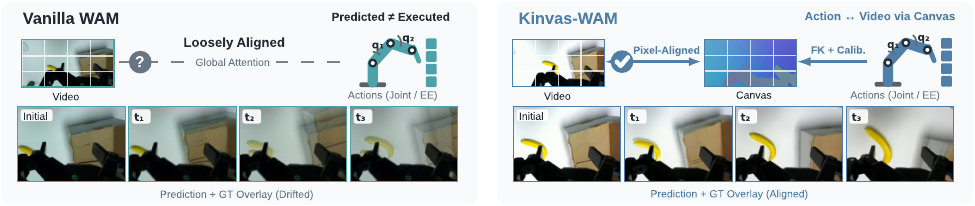}
    \caption{
   \textbf{The action--visual alignment gap.} \emph{Left}: A vanilla WAM predicts video and actions without an explicit geometric correspondence, allowing predicted visual outcomes to diverge from those observed during execution. \emph{Right}: \Ourname{} bridges both spaces using pixel-aligned kinematic canvas tokens from forward kinematics and calibration, improving action-visual consistency.
    }
    \vspace{-1em}
    \label{fig:motivation}
\end{figure*}

We attribute this degradation to the action-visual alignment gap (\Cref{fig:motivation}). Standard pixel reconstruction losses provide no direct supervision on 3D geometry, forcing the model to infer camera poses and kinematic chains purely from visual correlations. Prior methods attempt to inject 3D spatial grounding using auxiliary depth maps, segmentation masks, or point tracks~\cite{yan2026flexpi,huang2026pointworld,yu2026maskwam}. However, these approaches rely on extra sensors or noisy off-the-shelf estimators, and they still treat the robot's body as an arbitrary visual pattern rather than an articulated kinematic chain.

A robot, however, can readily access its own geometry: its joint state determines its 3D pose, and standard calibration defines each camera's viewpoint. We ask whether making this self-knowledge visible improves policy learning. We present \Ourname{}, which renders this known geometry into each camera's image space as a \emph{kinematic canvas} (Kinvas) and trains the WAM to predict it together with future observations and actions. Each canvas pixel represents a 3D point along its camera ray: on the robot it is the surface point, elsewhere a fixed point that still encodes the ray. The wrist-camera canvas directly reflects end-effector pose, so predicting future canvases effectively draws the action in pixels. In static views, our agent-centric foveation dynamically crops around the rendered end-effector to concentrate visual resolution on the manipulation region. The two streams then play complementary roles: the canvas asserts the kinematic hypothesis, and the video model predicts how the scene responds.

\Ourname{} integrates directly into existing WAMs without architectural modifications, simply ingesting the kinematic canvas as an additional stream alongside RGB views. It requires no dense 3D sensors or per-frame annotations, relying only on standard camera calibration as a lightweight form of weak 3D grounding. Built on Cosmos3-Nano and trained on DROID, \Ourname{} improves the RoboLab-120 success rate by 16.8 points over an RGB-only baseline trained on the same episodes, and by 7.7 points over the official Cosmos3-Nano policy. On RoboTwin, trained strictly on clean scenes, it lifts success in unseen randomized environments from 59.0\% to 68.2\%. Crucially, this spatial grounding makes the model resilient to viewpoint shifts. Under randomly placed exterior cameras, its success stays at 88.8\% while an RGB-only baseline falls to 65.0\%. On a real Franka robot, \Ourname{} transfers zero-shot and averages 82\% success across five tasks, against 39\% for the RGB-only baseline.

In summary, our contributions are:
\begin{itemize}
    \item The Kinematic Canvas, a spatially grounded representation for WAMs that projects forward kinematics and camera rays into image space as an auxiliary stream, turning abstract joint commands into visual pixel targets.
    \item Agent-centric foveation, a dynamic cropping mechanism driven by the robot's kinematic state and camera calibration, to allocate visual resolution to the interaction area without external visual tracking.
\end{itemize}

\section{Related Work}
\label{sec:related}

\mypara{Foundation Robot Policies}
Larger and more diverse robot datasets have enabled generalist policies across tasks and embodiments. Vision-language-action models (VLAs) adapt pretrained vision-language models for robot control~\cite{driess2023palme,brohan2023rt,kim2024openvla,black2024pi_0,intelligence2025pi05,bjorck2025gr00t,shukor2025smolvla,yang2026vlact}, generating discrete action tokens~\cite{brohan2023rt,kim2024openvla} or continuous predictions~\cite{team2024octo,black2024pi_0,liu2025rdt}. Their standard objective supervises actions without predicting the resulting scene changes. Video-based methods incorporate these changes through visual planning and learned dynamics~\cite{du2023learning,wu2024unleashing,cheang2024gr,shen2026videovla}, while world action models (WAMs) jointly predict future observations and actions~\cite{cen2025worldvla,zhang2026dreamvla}. Recent WAMs integrate both predictions into shared generative architectures~\cite{hu2024video,liang2025video,pai2025mimic,yuan2026fastwam,li2026lingbotva,ni2026gigaworld,guo2026video,kim2026cosmospolicy,wang2026openwam,zhang2026imagewam,chen2026uniwam,zhang2026world,an2026navawam}, allowing visual dynamics to inform control.
We build on Cosmos3~\cite{agarwal2026cosmos}, an omnimodal backbone for world simulation and action generation, and jointly predict a geometric canvas that explicitly connects camera rays with robot kinematics.
\vspace{2mm}

\mypara{Manipulation with Geometric and Motion Priors}
To give foundation robot policies more explicit spatial and kinematic guidance, prior work incorporates geometric and motion representations beyond RGB observations~\cite{zhang2025spatial,qu2025spatialvla,wilcox2025adapt3r,zhen20243dvla,shridhar2023perceiver,goyal2023rvt,rvt2,act3d,huang2023voxposer, chen2026robot}. 
Optical flow and point tracks capture scene dynamics~\cite{chen2026flowwam,ko2024learning,wen2023any,zhang2025actron3d,bharadhwaj2024track2act,xu2024flow,chen2025g3flow}, while 3D human trajectories guide motion
planning~\cite{wang2023mimicplay,chen2025vidbot,li2026scalable,bahety2024screwmimic,yang2025egovla}. Robot trajectories can also be projected or rendered into visual conditions for world modeling~\cite{wu2026oscar,Xu2026kinema4D,alzayer2026masked,chen2026bridgev2w,bai2026ioi,jangir2026doppel,kim2026rofacto}. Point-cloud policies~\cite{ze20243dp,ke20243ddiffuseractor,huang2024rekep} and 3D motion world models~\cite{huang2026pointworld,lei2026world} further ground control and planning in metric space. Obtaining these representations can require depth estimation, tracking, or scene reconstruction, while sparse trajectories alone leave physical link geometry unspecified. In contrast, our method derives dense robot geometry from readily available URDF meshes and robot kinematics without depth sensing or scene reconstruction.

\mypara{Camera conditioning}
Camera geometry provides a complementary reference linking visual observations to the robot's action frame. Prior work leverages it as an input condition for video generation and world modeling~\cite{wang2024motionctrl,he2025cameractrl,bai2025recammaster,jang2026raxel,yang2023learning,xu2024camco}, as well as viewpoint generalization in robot policies~\cite{tian2024view,zhen2026actionimages,jiang2026you}. In contrast, \Ourname{} encodes time-varying camera geometry into a canvas and predicts it jointly with robot geometry, future video, and actions, explicitly coupling viewpoint changes with robot motion.

\section{Method}
\label{sec:method}

\begin{figure*}[ht]
    \centering
    \includegraphics[trim=33bp 17bp 38bp 19bp,clip,width=\textwidth]{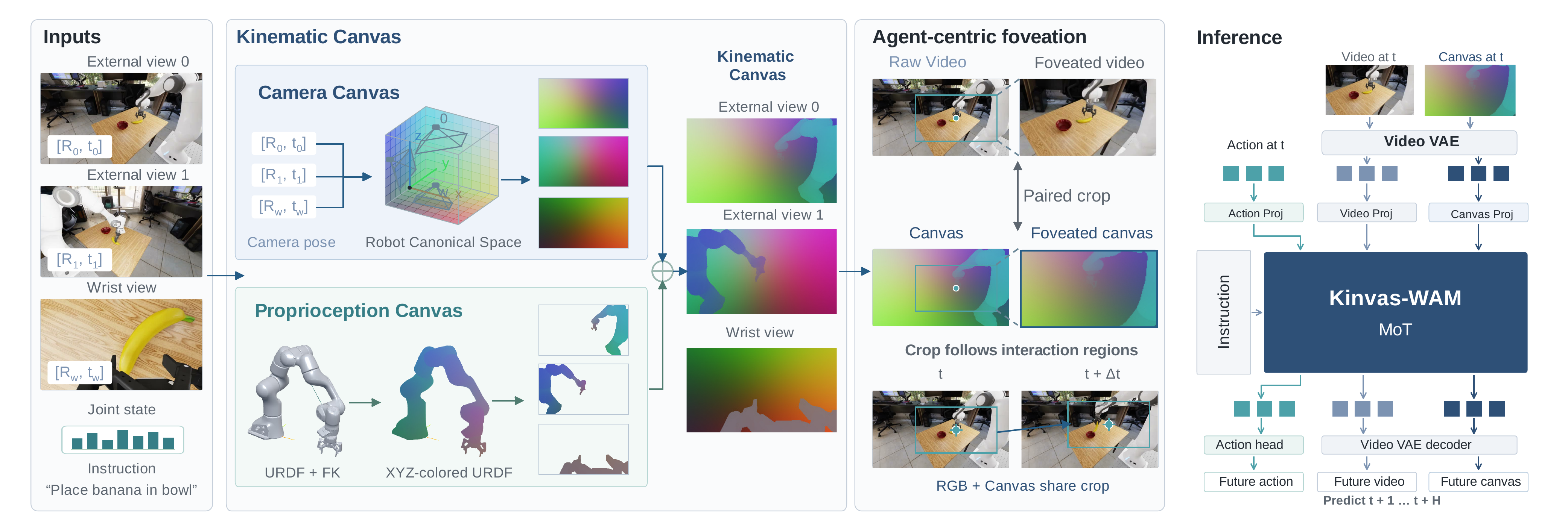}
    \caption{
   \textbf{Pipeline.} \emph{Left:} from the known camera poses, the joint state and the robot URDF mesh, a shared ray formulation places the camera geometry and the robot surface in a common canonical 3D space and renders them as the camera canvas and the proprioception canvas; the two combine into the kinematic canvas, which agent-centric foveation crops around the interaction-rich region. \emph{Right:} at inference, given the current observation, state and instruction, \Ourname{} jointly predicts the future action, video and kinematic canvas.  
    }
    \label{fig:pipeline}
\end{figure*}

To bridge the action-visual alignment gap in WAMs (\Cref{sec:intro}), we introduce the Kinematic Canvas (Kinvas)—a pixel-aligned representation of camera geometry and robot kinematics. Kinvas is predicted jointly with future video and actions, requiring no backbone modifications or per-frame 3D annotations—only standard calibration and the robot's URDF.

In the rest of this section we outline the preliminaries (\Cref{sec:preliminary}), and then detail our core components: (i) a \emph{camera canvas} (\Cref{sec:method_cam}) encoding per-pixel viewing rays for explicit pose and multi-view geometric grounding; (ii) a \emph{proprioception canvas} (\Cref{sec:method_proprio}) projecting the robot's 3D geometry into image space, expressing joint states in a visual format native to video backbones; and (iii) \emph{agent-centric foveation} (\Cref{sec:method_foveation}), dynamically cropping static views around the end-effector to concentrate resolution on the manipulation region. Finally, \Cref{sec:method_training} details the unified training framework (\Cref{fig:pipeline}).

\subsection{Preliminaries}
\label{sec:preliminary}

At time $t$, a WAM receives a language instruction $\ell$, the current multi-view observation $o_t=\{o_t^{i}\}_{i=1}^{V}$, comprising $V$ synchronized wrist and static camera views tiled into a single image, and the proprioceptive state $q_t$ (joint positions and gripper state). The model jointly predicts future observations $o_{t+1:t+H}$ and an action chunk $a_{t+1:t+H}$ over a horizon of $H$ control steps:
\begin{equation}
    p_{\theta}\big(o_{t+1:t+H},\, a_{t+1:t+H} \mid o_t, q_t, \ell\big).
    \label{eq:wam}
\end{equation}

Image frames are encoded into latent tokens by a pretrained VAE, and future observation and action tokens are generated jointly via flow matching~\cite{lipman2022flow}. Let $x = (x^o, x^a)$ denote the clean target tokens for future observations and actions, and $c$ collect the clean conditioning tokens encoding $(o_t, q_t, \ell)$. Given Gaussian noise $\epsilon = (\epsilon^o, \epsilon^a)$ and a shared noise level $\sigma\in[0,1]$, the network takes the noised joint state tokens $x_\sigma=(1-\sigma)\,x+\sigma\epsilon$ and regresses the velocity for each modality $m \in \{o, a\}$:
\begin{equation}
    \mathcal{L}_{\mathrm{FM}}^{m} = \mathbb{E}_{x,\epsilon,\sigma}\,\big\| v_\theta^{m}(x_\sigma, \sigma \mid c) - (\epsilon^{m} - x^{m}) \big\|_2^2 ,
    \label{eq:fm}
\end{equation}
optimizing $\mathcal{L}_{\mathrm{WAM}} = \mathcal{L}_{\mathrm{FM}}^{o} + \mathcal{L}_{\mathrm{FM}}^{a}$.

\subsection{Camera Canvas}
\label{sec:method_cam}

Existing WAMs~\cite{yuan2026fastwam,ye2026dreamzero} and VLAs~\cite{black2024pi_0} predict actions directly from appearance, leaving the mapping between 2D pixels and 3D space implicit. 
Camera calibration makes this projection geometry explicit: intrinsics associate each pixel with a 3D ray, and extrinsics transform these rays into the robot-base coordinate frame. 
Expressing all static and wrist views in this shared 3D space aligns multi-view observations directly with the robot's kinematic frame.

We encode camera calibration into a per-pixel \emph{camera canvas}. For a view with intrinsics $K$, camera-to-base rotation $R_t\in\mathrm{SO}(3)$, and translation $T_t\in\mathbb{R}^3$ at time $t$ (omitting the view index $i$ for clarity), the canvas assigns each pixel $(u,v)$ a 3D vector $C_{\mathrm{cam},t}(u,v) = f_{\mathrm{cam}}(R_t, T_t, K; u, v) \in \mathbb{R}^3$, forming a map $C_{\mathrm{cam},t}\in\mathbb{R}^{h\times w\times 3}$ at the view's resolution. Rather than six-channel Pl\"ucker rays~\cite{sitzmann2021light}, we adopt the three-channel Raxel encoding~\cite{jang2026raxel} so that the canvas can be processed by the same three-channel video VAE as RGB observations (\Cref{sec:method_training}):
\begin{equation}
    C_{\mathrm{cam},t}(u,v) = R_t\,\mathbf{d}(u,v) + T_t ,
    \label{eq:raxel}
\end{equation}
where $\mathbf{d}(u,v)=K^{-1}\tilde{\mathbf{u}}/\lVert K^{-1}\tilde{\mathbf{u}}\rVert$ is the unit ray direction in the camera frame for homogeneous pixel $\tilde{\mathbf{u}}=[u,v,1]^\top$. Geometrically, \Cref{eq:raxel} gives the 3D point at unit distance along each pixel's ray in the robot-base frame. We center these coordinates at a fixed workspace origin and scale them to the VAE's $[-1,1]$ input range (\Cref{sec:method_training}). Computed for every view and frame, $C_{\mathrm{cam},t}$ remains constant across time for static cameras while varying with the end-effector pose for wrist-mounted cameras. This unified representation provides two key benefits:

\vspace{1mm}
\mypara{Multi-view Grounding}
To preserve the input format of single-view video models, WAMs typically tile multiple views into a single composite frame~\cite{agarwal2026cosmos,ye2026dreamzero,yuan2026fastwam}, leaving the geometric relationship between views implicit. Because every Raxel is expressed in the robot-base frame, the camera canvas anchors all tiled regions in a shared 3D coordinate system—explicitly encoding where each camera is located and how the views geometrically correspond.

\vspace{1mm}
\mypara{Wrist Canvas as Action Cues}
Because a wrist camera is rigidly mounted to the arm, its pose directly tracks the 6-DoF pose of the end-effector. Consequently, the wrist-camera canvas encodes the current end-effector pose in the conditioning frame and traces its future trajectory across predicted frames. This projects the robot's spatial motion directly into pixel space, allowing the pretrained video backbone to predict actions and their visual outcomes within a unified image representation.

\subsection{Proprioception Canvas}
\label{sec:method_proprio}

While the camera canvas (\Cref{sec:method_cam}) grounds the scene geometrically, informing the model where the cameras are and how the views align in 3D, it says little about the robot's articulated body and physical extent. Because a robot knows its own kinematics exactly, its body serves as a precise 3D anchor in every view. Analogous to the camera canvas, we add the \emph{proprioception canvas} as a pixel-aligned signal that renders the robot's surface geometry into each view, rather than relying solely on the raw state vector $q_t$. This visual representation anchors the robot's actions and physical interactions directly in 3D space.

We define the proprioception canvas $C_{\mathrm{proprio},t}\in\mathbb{R}^{h\times w\times 3}$ as a masked map of 3D surface positions in the robot-base frame. Given $q_t$, we pose the robot's URDF mesh via forward kinematics, $\mathcal{V}_t=\mathrm{FK}(q_t)\cdot\mathcal{V}$, and rasterize it from each camera. For each robot pixel, rasterization returns the ray distance $D_t(u,v)$ from the camera to the surface. Unlike the camera canvas, which evaluates rays at unit distance, the proprioception canvas scales each ray by $D_t(u,v)$ to recover the surface point $\mathbf{P}_t(u,v)=D_t(u,v)\,R_t\,\mathbf{d}(u,v)+T_t$:
\begin{equation}
    C_{\mathrm{proprio},t}(u,v) =
    \begin{cases}
        \mathbf{P}_t(u,v), & \text{if $(u,v)$ sees the robot},\\
        \mathbf{b}, & \text{otherwise},
    \end{cases}
    \label{eq:proprio}
\end{equation}
with constant background $\mathbf{b}$. As with the camera canvas, these 3D coordinates are mapped into RGB space for the video VAE (\Cref{sec:method_training}). Each robot surface point thus receives the same color across cameras, helping the model match parts across views and localize them in 3D (\Cref{fig:pipeline}).

\subsection{Agent-centric Foveation}
\label{sec:method_foveation}

Unlike wrist cameras, where end-effector motion induces global pixel changes, static views consist mostly of unchanging backgrounds with manipulation localized to small regions.
Under a fixed token budget, encoding full static frames wastes capacity on background and leaves interaction regions under-resolved.

We introduce \emph{agent-centric foveation} to concentrate resolution on the active workspace in static views while leaving wrist views unchanged. Using forward kinematics on $q_t$, we obtain the 3D end-effector position $\mathbf{g}_t \in \mathbb{R}^3$ in the robot-base frame and project it into each static view $i$ as $\mathbf{u}^{i}_{t} = \pi(K^{i}, R^{i}, T^{i}; \mathbf{g}_t)$. We then crop a fraction $\alpha \in (0,1]$ around $\mathbf{u}^{i}_{t}$ and resize back to the native resolution $h \times w$:
\begin{equation}
    \tilde{o}^{i}_{t} = \Phi_{\mathrm{fov}}\big(o^{i}_{t};\, \mathbf{u}^{i}_{t}, \alpha\big) = \mathrm{Resize}\big(\mathrm{Crop}(o^{i}_{t};\, \mathbf{u}^{i}_{t}, \alpha h, \alpha w)\big),
    \label{eq:fov}
\end{equation}
increasing effective spatial resolution in the manipulation region by $1/\alpha$ without extra annotations. This crop updates the camera intrinsics from $K^{i}$ to $K'^{i}_{t}$, allowing both canvases to be rendered directly in the foveated view (\Cref{fig:pipeline}). More details are given in \Cref{sec:app_canvas_details}.

\subsection{Pipeline and Training}
\label{sec:method_training}

\mypara{Kinematic canvas composition}

The camera and proprioception canvases share the same 3D representation and differ only in the signed distance placed along each ray: the proprioception canvas uses the robot-surface distance (\Cref{eq:proprio}), whereas the camera canvas uses a unit distance (\Cref{eq:raxel}). We can therefore merge both signals into a single canvas per view:
\begin{equation}
\begin{aligned}
    C_t(u,v) &= z_t(u,v)\, R_t\,\mathbf{d}(u,v) + T_t, \\
    z_t(u,v) &=
    \begin{cases}
        D_t(u,v), & \text{if $(u,v)$ sees the robot},\\
        -\lambda, & \text{otherwise},
    \end{cases}
\end{aligned}
\label{eq:kinvas}
\end{equation}
where $\lambda > 0$ is a fixed offset. Foreground pixels map to their 3D surface points on the robot, while background pixels map to points at distance $\lambda$ behind the camera center. The sign of $z_t$ separates the robot from the background while preserving the ray geometry of every pixel. By default, we rasterize only the end-effector so the rest of the arm does not occlude background rays across the image. For static views, we compute exact foveated canvases by evaluating \Cref{eq:kinvas} directly with the adjusted intrinsics $K'_t$, leaving wrist views unchanged. Finally, we center and squash the 3D coordinates into $[-1,1]$ for the video VAE and tile all views into a composite frame $C_{\mathrm{kin},t}$ aligned with the layout of $o_t$ (\Cref{sec:app_canvas_details}).

\vspace{1mm}
\mypara{Model architecture}
\Ourname{} is a drop-in modality that needs no change to the backbone. It enters as one more video stream, so it applies to any WAM that jointly generates video and actions. We instantiate our WAM based on Cosmos3-Nano~\cite{agarwal2026cosmos}, where the kinematic branch matches the observation video in frames, resolution, and layout, shares the frozen video VAE, and reuses the observation tokens' projections, positional indices, and noise level. The only new parameter is a learnable modality embedding, and all observation, kinematic, and action tokens attend to each other under the backbone's attention mask. The model extends \Cref{eq:wam} to 
\begin{equation}
\begin{aligned}
    p_{\theta}\big( & o_{t+1:t+H},\, C_{\mathrm{kin},t+1:t+H}, \\
    & a_{t+1:t+H} \mid o_t, C_{\mathrm{kin},t}, q_t, \ell \big).
\end{aligned}
\label{eq:kinvas_wam}
\end{equation}
At inference, $C_{\mathrm{kin},t}$ is rendered from the current calibration and proprioceptive state, and the future canvases are generated together with the future observations and actions.

\vspace{1mm}
\mypara{Training}
We train with the flow-matching objective of \Cref{eq:fm} across the observation, kinematic, and action tokens, $\mathcal{L}=\mathcal{L}^{o}_{\mathrm{FM}}+\mathcal{L}^{C}_{\mathrm{FM}}+\mathcal{L}^{a}_{\mathrm{FM}}$. We apply shared token dropout by masking the same random subset (fraction $\rho$) of corresponding future observation and kinematic tokens, keeping the two streams aligned. Additional training and implementation details are given in \Cref{sec:app_impl}.

\section{Experiments}
\label{sec:exp}

We evaluate whether the kinematic canvas improves closed-loop control in simulation and on a real robot (\Cref{sec:simulation-evaluation,sec:real-world}), how well the policy generalizes to unseen scenes and camera placements (\Cref{sec:robustness}), and how individual components affect performance (\Cref{sec:ablation}).

\begin{table*}[t]
\centering
\footnotesize
\begin{minipage}[t]{0.60\textwidth}
\vspace{0pt}
\centering
\setlength{\tabcolsep}{4pt}
\begin{tabular}{@{}lcrr@{}}
\toprule
Method & Family & SR (\%) $\uparrow$ & Score $\uparrow$ \\
\midrule
\rowcolor{groupgray}
\multicolumn{4}{@{}l}{\emph{Public leaderboard (Open-sourced)}} \\
FLUX 3 Action~\cite{blackforestlabs2026flux3action}                & WAM & 42.9 & - \\
Atomic-WAM~\cite{shi2026atomicwam}           & WAM & 39.6 & 55.5 \\ 
Cosmos3-Nano-Policy~\cite{agarwal2026cosmos}          & WAM     & 36.8 & 51.9 \\
$\pi_{0.5}$~\cite{intelligence2025pi05}                  & VLA     & 28.0 & 43.4 \\
DreamZero~\cite{ye2026dreamzero}                    & WAM     & 25.7 & 39.8 \\
Cosmos3-Edge~\cite{agarwal2026cosmos}                 & WAM     & 22.9 & -- \\
$\pi_0$-FAST~\cite{pertsch2025fast}                 & VLA     & 15.5 & 26.9 \\
\addlinespace[2pt]
\midrule
\rowcolor{groupgray}
\multicolumn{4}{@{}l}{\emph{Ours (Trained with 50\% data with calibration)}} \\
RGB-only                  & WAM     & 27.7 & 44.8 \\
\Ourname{}                   & WAM     & \textbf{44.5} & \textbf{59.0} \\
\bottomrule
\end{tabular}
\caption{\textbf{Quantitative Results on RoboLab-120~\cite{yang2026robolab}.} Kinvas-WAM substantially improves over RGB-only and surpasses the official Cosmos3-Nano policy, which uses more training data and compute. Public leaderboard results are included for context.}
\label{tab:robolab120}
\end{minipage}\hfill
\begin{minipage}[t]{0.38\textwidth}
\vspace{0pt}
\centering
\setlength{\tabcolsep}{4pt}
\begin{tabular}{@{}>{\raggedright\arraybackslash}p{3.0cm}rr@{}}
\toprule
Method & SR (\%) $\uparrow$ & \begin{tabular}[b]{@{}r@{}}Progression\\(\%) $\uparrow$\end{tabular} \\
\midrule
\mbox{DreamZero-DROID} \cite{ye2026dreamzero}        & 41.0 & 66.4 \\
\mbox{Cosmos3-Nano-Policy} \cite{agarwal2026cosmos}               & 61.0 & - \\
$\pi_{0.5}$ \cite{intelligence2025pi05} & 65.0 & 84.6 \\
\midrule
RGB-only               & 56.0 & 79.7 \\
\Ourname{}       & \textbf{68.0} & \textbf{87.3} \\
\bottomrule
\end{tabular}
\caption{\textbf{Results on REALM~\cite{sedlacek2026realm}.} Kinvas-WAM achieves the highest reported success rate and task progression among the listed methods.}
\label{tab:realm}
\end{minipage}
\end{table*}

\subsection{Datasets and Benchmarks}
\label{sec:experimental-setup}

\mypara{DROID}
DROID~\cite{khazatsky2024droid} is a large real-world teleoperation dataset of single-arm Franka demonstrations collected across many labs and environments. Each demonstration has one wrist camera and two exterior cameras that together cover the robot and its workspace. We recover metric extrinsics for the exterior cameras with PointWorld~\cite{huang2026pointworld} and keep the 34,198 episodes where this succeeds, about $50\%$ of the dataset. We use DROID as the training set to post-train \Ourname{} and evaluate on RoboLab, REALM and the real robot without scene-specific finetuning.
\begin{figure*}[th]
  \centering
  \includegraphics[width=\linewidth]{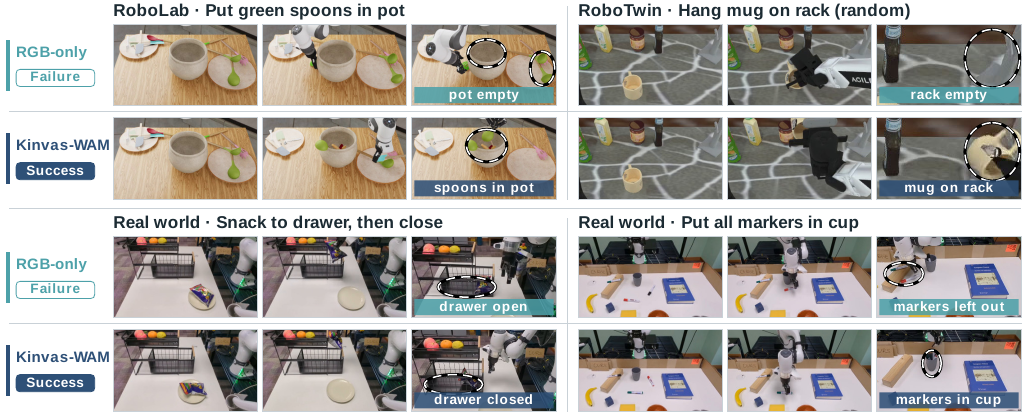}
\vspace{-2em}
  \caption{\textbf{Qualitative rollouts in simulation and the real world.}
  \emph{Top}: spoons into a pot (RoboLab~\cite{yang2026robolab}) and a mug onto a rack (RoboTwin~2.0~\cite{chen2025robotwin}, randomized).
  \emph{Bottom}: a snack into a drawer and markers into a cup, on the real robot.
  RGB-only is above \Ourname{}, with frames ordered left to right. RGB-only fails while \Ourname{} completes the task.}
  \label{fig:robolab-qual}
\vspace{-1em}
\end{figure*}

\mypara{RoboLab}
RoboLab-120~\cite{yang2026robolab} is a high-fidelity simulation benchmark built on Isaac Lab~\cite{mittal2025isaac} for evaluating generalist policies trained on real-world robot data. 
The benchmark contains 120 language-conditioned tasks spanning visual grounding, relational reasoning, and procedural manipulation.
We run 10 episodes per task using the default instruction, totaling 1,200 closed-loop episodes per policy. 

\mypara{REALM}
REALM~\cite{sedlacek2026realm} is another real-to-sim validated benchmark that evaluates DROID policies for generalization in high-fidelity simulation. It rebuilds the DROID (Franka) setup in Isaac Sim~\cite{NVIDIA_Isaac_Sim} with system-identified control, and covers seven manipulation skills across ten tasks. We evaluate in the default, unperturbed setting with 10 episodes per task, 100 episodes per policy.

\mypara{RoboTwin}
RoboTwin 2.0~\cite{chen2025robotwin} evaluates dual-arm manipulation with an ALOHA-AgileX robot in SAPIEN~\cite{xiang2020sapien}, providing a different embodiment, simulator, and visual domain from DROID. The policy receives one head-camera view and two wrist-camera views and predicts 12 arm-joint positions and two gripper commands. Following the official benchmark protocol, we train on 50 clean demonstration episodes per task and evaluate in both clean and randomized scenes across all 50 tasks, using 100 evaluation episodes per task per scene setting. Randomized evaluation measures generalization to unseen scene variations. 

\begin{table}[t]
\centering
\footnotesize
\setlength{\tabcolsep}{4pt}
\begin{tabular}{@{}lccc@{}}
\toprule
Method & Clean & Randomized & Avg. \\
\midrule
\rowcolor{groupgray}
\multicolumn{4}{@{}l}{\emph{VLA}} \\
RDT~\cite{liu2025rdt}                          & 34.5 & 13.7 & 24.1 \\
X-VLA~\cite{zheng2026xvla}                     & 68.0 & 20.9 & 44.5 \\
Spatial Forcing~\cite{li2026spatialforcing}          & 77.2 & 26.7 & 52.0 \\
$\pi_{0.5}$~\cite{intelligence2025pi05}            & 70.7 & 46.0 & 58.4 \\
GigaBrain-0.7~\cite{team2026gigabrain}            & 66.8 & 67.9 & 67.4 \\
\midrule
\rowcolor{groupgray}
\multicolumn{4}{@{}l}{\emph{WAM}} \\
Fast-WAM~\cite{yuan2026fastwam}                 & 77.8 & 1.9  & 39.9 \\
BagelVLA~\cite{hu2026bagelvla}                                & 75.3 & 20.5  & 47.9 \\
Image-WAM~\cite{zhang2026imagewam}                               & 85.0 & 37.6  & 61.3 \\
OpenWAM-$\alpha$~\cite{wang2026openwam}         & 89.4 & 48.7 & 69.0 \\
UniWAM~\cite{chen2026uniwam}         & 75.1 & 67.6 & 71.3 \\
\midrule
\rowcolor{groupgray}
\multicolumn{4}{@{}l}{\emph{Ours}} \\
RGB-only                 & 83.5 & 59.0 & 71.2 \\
\Ourname{}               & \textbf{90.2} & \textbf{68.2} & \textbf{79.2} \\
\bottomrule
\end{tabular}
\caption{\textbf{RoboTwin 2.0, train on clean-only data.} Our method consistently outperforms the RGB-only baseline in both in-domain and out-of-domain evaluation.}
\vspace{-1em}
\label{tab:robotwin-clean}
\end{table}

\subsection{Simulation Benchmark Performance}
\label{sec:simulation-evaluation}

We first test whether the kinematic canvas improves closed-loop control on benchmarks with different robots and simulators.
To demonstrate its benefit, we compare \Ourname{} on all benchmarks with an \emph{RGB-only} baseline that uses the same architecture and training episodes but omits the kinematic canvas.
At each policy update, we predict and execute a 32-step action chunk
  before obtaining a new observation and replanning.

\mypara{RoboLab}
\Cref{tab:robolab120} summarizes quantitative evaluation on RoboLab-120~\cite{yang2026robolab}. \Ourname{} ranks among the top open-sourced WAM and VLA entries on the public leaderboard, which we include for context since their training protocols and data usage may differ. Compared with the RGB-only baseline, \Ourname{} improves the success rate from 27.7 to 44.5 and the average score from 44.8 to 59.0 (pooled over episodes). It also surpasses the official Cosmos3-Nano policy~\cite{agarwal2026cosmos}, which shares our architecture but trains on the full DROID dataset with about $8\times$ more compute, while \Ourname{} uses only half of the DROID episodes for training. \Cref{fig:robolab-qual} shows paired rollouts where RGB-only fails and Kinvas-WAM succeeds.

\begin{figure*}[ht]
    \centering
    \includegraphics[width=\textwidth]{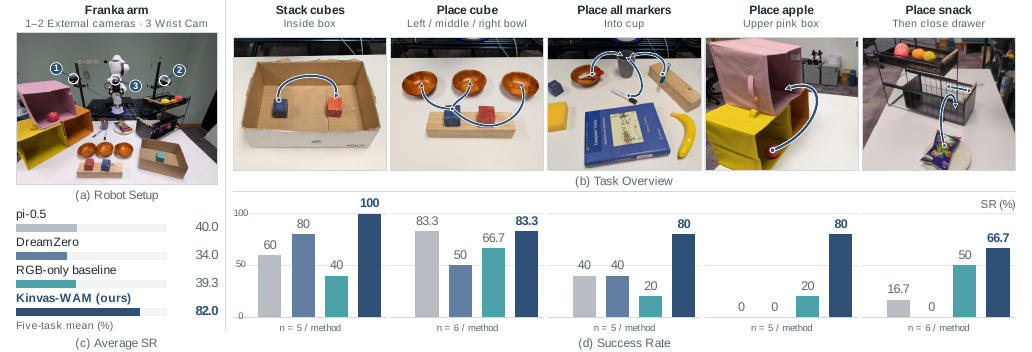}
  \vspace{-1em}
    \caption{\textbf{Zero-shot real-world evaluation.}
    (a) Franka arm setup with the exterior cameras and the wrist camera.
    (b) Illustration of five tasks requiring spatial understanding and reasoning. 
    (c) Average success rate.
    (d) Per-task success rates for $\pi_{0.5}$~\cite{intelligence2025pi05}, DreamZero~\cite{ye2026dreamzero}, the RGB-only baseline and
    \Ourname{}.}
  \vspace{-0.5em}
    \label{fig:realworld}
\end{figure*}

\begin{figure*}[ht]
  \centering
  \includegraphics[width=\textwidth]{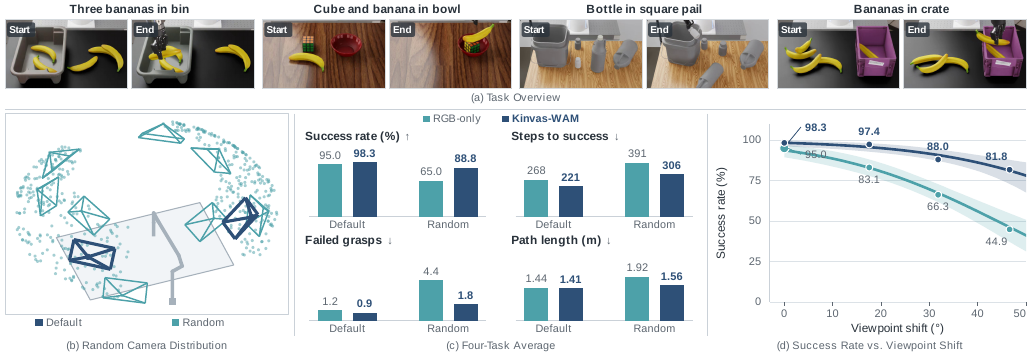}
  \vspace{-1em}
\caption{\textbf{Camera robustness on RoboLab tasks.}
  (a)~Example \Ourname{} rollouts at the default cameras.
  (b)~The 480 random exterior-camera positions.
  (c)~Task-averaged success rate, steps to success, failed grasps and path length at default and random cameras.
  (d)~Success versus the angular shift of the exterior cameras from their default directions, with 95\% bootstrap bands.}
  \label{fig:random-camera}
  \vspace{-1em}
\end{figure*}

\mypara{REALM}
On REALM (\Cref{tab:realm}), \Ourname{} attains the best success rate and task progression, on par with $\pi_{0.5}$~\cite{intelligence2025pi05} and ahead of the official Cosmos3-Nano~\cite{agarwal2026cosmos} and DreamZero-DROID~\cite{ye2026dreamzero} policies. Over RGB-only, it improves the success rate from 56.0 to 68.0 and the task progression from 79.7 to 87.3.

\mypara{RoboTwin}
On RoboTwin, we test whether the kinematic canvas can also be applied to the bi-manual robot with two wrist cameras and one head camera. We train on clean demonstrations only (50 episodes per task), so the randomized scenes are unseen and measure generalization (\Cref{tab:robotwin-clean}). Both models see the same clean data, yet \Ourname{} improves over RGB-only from 83.5 to 90.2 on clean scenes and from 59.0 to 68.2 on the unseen randomized scenes, with the larger gain on the unseen ones. \Ourname{} generalizes better and uses the data more efficiently. Training on all demonstrations, clean and randomized, also improves over RGB-only (\Cref{tab:robotwin-all}).

\subsection{Zero-shot Real-world Evaluation}
\label{sec:real-world}

We further test whether the gains of \Ourname{} carry over to a physical robot. The deployment is zero-shot, in terms of environments and objects involved. We post-train the policy only on the public DROID dataset and deploy it directly on our real Franka setup, without collecting any demonstrations on it or applying any fine-tuning or adaptation to the target environment or tasks.

\mypara{Setup}
We evaluate on a Franka Research~3 arm with a Robotiq gripper, a ZED~Mini wrist camera and two ZED~2i exterior cameras, following the DROID protocol~\cite{khazatsky2024droid} (\Cref{fig:realworld}(a)). The policy predicts 32-step chunks and executes the first 16 per replan under joint impedance control at 15\,Hz. 
The exterior cameras are calibrated once, and the wrist camera pose comes from forward kinematics and the calibrated end-effector-to-camera transform. We render the kinematic canvas on the policy server, with no online adaptation or human intervention.

\mypara{Tasks}
We evaluate five manipulation tasks, each probing a different challenge (\Cref{fig:realworld}(b)): \emph{stacking a cube} inside a box involves occlusion,  \emph{cube-to-bowl} requires spatial understanding, \emph{markers-to-cup} adds distractors, \emph{apple-to-box} imposes a spatial constraint, and \emph{snack-to-drawer} demands high precision.
For each task, we define the objects, initial layout, and binary success criterion before collecting trials, and evaluate all policies using the same criteria. The evaluator is blinded to the identity of the policy being tested.

\mypara{Results}
We compare \Ourname{} with the RGB-only baseline, DreamZero~\cite{ye2026dreamzero} and $\pi_{0.5}$~\cite{intelligence2025pi05} over 27 trials per method from matched initial conditions. \Ourname{} achieves 82\% mean success across five tasks (average over tasks, $n=27$ trials per method), against 40\% for $\pi_{0.5}$, 39\% for RGB-only and 34\% for DreamZero (\Cref{fig:realworld}(c,d)). It matches or exceeds every baseline on all five tasks, demonstrating better spatial grounding capability.

\subsection{Robustness to Random Camera Positions}
\label{sec:robustness}

A deployed robot, for example in a new lab, rarely has the exact camera placement used in training, so a policy must generalize to unseen viewpoints. 
We test it on RoboLab by drawing both exterior cameras from a wide band on a sphere around the workspace (\Cref{fig:random-camera}(b)), giving each episode an unseen viewpoint shared by both models. Under random cameras the RGB-only baseline drops sharply, with far more steps and failed grasps, while \Ourname{} stays near its default-camera success (\Cref{fig:random-camera}(c)). Success also falls off steeply for the baseline as the cameras rotate further from their default directions, whereas \Ourname{} degrades only gradually out to $50^\circ$ (\Cref{fig:random-camera}(d)). We match the four shown RoboLab-120 tasks on default-camera success to remove task-difficulty effects, so these averages are descriptive. The kinematic canvas thus improves robustness to camera viewpoint changes.

\subsection{Ablation Study}
\label{sec:ablation}

We run all ablations on RoboLab-120. Every variant trains for 10k iterations with the same data, optimization and inference, so each row changes only the ablated component (details in \Cref{sec:app_config}).

\vspace{0.5em}
\mypara{Component contributions}
Starting from the RGB-only baseline, we add the components of \Ourname{} one at a time (\Cref{tab:ablation-component}). The camera canvas, the proprioception canvas and agent-centric foveation each help on their own, by similar margins (+4.3\%, +5.3\% and +4.1\% in success rate). Combining the two canvases helps more, which shows that spatial grounding is useful. Adding foveation on top gives a further gain, so focusing on the interaction-rich region around the gripper also helps. Combining all three components gives the best result, +16.8\% over the baseline.

\begin{table*}[t]
\centering
\footnotesize
\begin{minipage}[b]{0.54\textwidth}
\centering
\setlength{\tabcolsep}{5pt}
\begin{tabular}[b]{@{}cccrr@{}}
\toprule
Camera & Proprioception & Foveation & SR (\%) $\uparrow$ & Score $\uparrow$ \\
\midrule
--    & --    & --    & 27.7 & 44.8 \\
\checkmark & --    & --    & 32.0 & 46.1 \\
--    & \checkmark & --    & 33.0   & 47.8   \\
--    & --    & \checkmark & 31.8 & 47.2 \\
\checkmark & \checkmark & --    & 39.3 & 53.3 \\
\midrule
\checkmark & \checkmark & \checkmark & \textbf{44.5} & \textbf{59.0} \\
\bottomrule
\end{tabular}
\end{minipage}\hfill
\begin{minipage}[b]{0.42\textwidth}
\centering
\setlength{\tabcolsep}{6pt}
\begin{tabular}[b]{@{}lrr@{}}
\toprule
Canvas use & SR (\%) $\uparrow$ & Score $\uparrow$ \\
\midrule
None (RGB-only)            & 27.7 & 44.8 \\
Condition only (input)     & 37.8 & 50.8 \\
Predict only (output)      & 34.8 & 50.1 \\
Condition + predict (ours) & \textbf{44.5} & \textbf{59.0} \\
\bottomrule
\end{tabular}
\end{minipage}

\begin{minipage}[t]{0.54\textwidth}
\caption{\textbf{Component study on RoboLab-120.} Each variant changes one component and keeps the other training and evaluation settings the same. }
\label{tab:ablation-component}
\label{tab:ablation}
\end{minipage}\hfill
\begin{minipage}[t]{0.42\textwidth}
\caption{\textbf{Canvas prediction vs.\ conditioning.} We condition the policy on the current kinematic canvas, predict future canvases, or do both. Doing both is clearly best.}
\label{tab:ablation-io}
\end{minipage}
\end{table*}

\begin{figure*}[t]
    \centering
    \includegraphics[width=\textwidth]{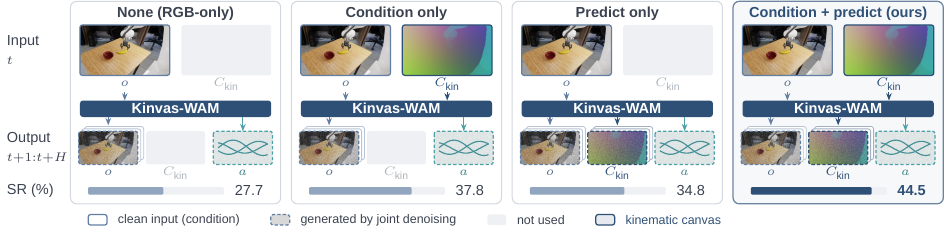}
    \caption{\textbf{Canvas conditioning vs.\ prediction (\Cref{tab:ablation-io}).} All four variants share the \Ourname{} backbone, the video stream $o$ and the action output $a$, and differ only in where the kinematic canvas $C_{\mathrm{kin}}$ appears. Solid frames are clean inputs at time $t$, dashed noisy frames are generated for $t{+}1{:}t{+}H$ by joint denoising (\Cref{eq:kinvas_wam}), and grey slots are unused. \emph{Condition only} feeds the current canvas $C_{\mathrm{kin},t}$ but generates no future canvas. \emph{Predict only} has no input canvas and generates $C_{\mathrm{kin},t+1:t+H}$ together with the future video and actions. Ours does both. Bars show the RoboLab-120 success rate on a shared 0--50\% scale.}
    \label{fig:canvas-io}
\end{figure*}

\vspace{0.5em}
\mypara{Canvas prediction vs.\ conditioning}
\Cref{tab:ablation-io} shows how the policy uses the kinematic canvas as condition and as future prediction. We compare conditioning on the current canvas only, predicting future canvases only, and doing both (\Cref{fig:canvas-io}). Each alone improves over the RGB-only baseline, and doing both is clearly best. Prediction-only is slightly below condition-only, likely because it drops the input canvas, which is how the foveation crop reaches the model. Prediction-only also adds canvas tokens to the generator yet performs worse than \Ourname{}, which shows that the improvement does not come simply from adding more tokens.
The gain therefore comes from both conditioning on the canvas and generating it, not from either alone. 
\Cref{sec:app_alignment} gives qualitative comparisons of the generated video and predicted kinematic canvas, with overlays for inspecting their spatial agreement.

\begin{figure*}[t]
    \centering
    \includegraphics[width=\textwidth]{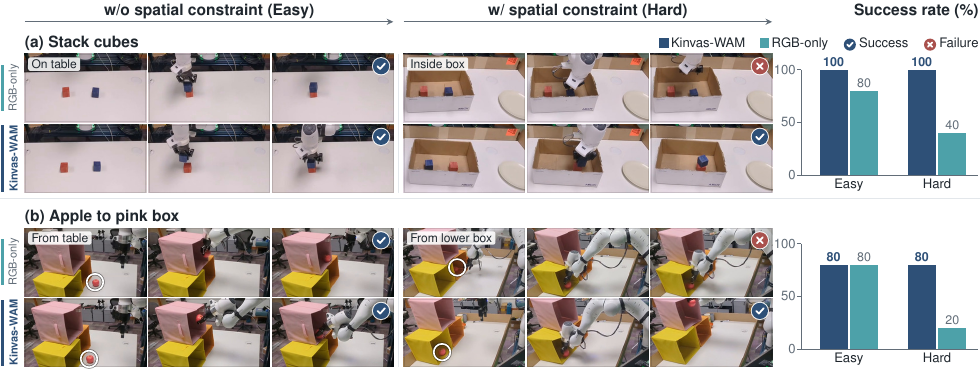}
    \vspace{-1.5em}
\caption{\textbf{The kinematic canvas improves spatially constrained manipulation.} Real-world rollouts of the RGB-only baseline and \Ourname{}, three chronological keyframes each; the corner mark gives the episode outcome, and the circle marks where the apple starts. Without the spatial constraint (Easy: tabletop), both models solve the tasks; with it (Hard: cube inside a box, apple from the lower box), the RGB-only baseline fails while \Ourname{} succeeds. Success rates are over 5 trials per condition.}
    \vspace{-1em}
    \label{fig:spatial-counterfactual}
\end{figure*}

\vspace{0.5em}
\mypara{The kinematic canvas improves real-world manipulation}
\Cref{fig:spatial-counterfactual} shows that Kinvas helps most on spatially demanding tasks. Stacking a cube and picking an apple are easy on a tabletop for both models, but moving the cube into a box or lifting the apple from a low box drops the RGB-only baseline to 40\% and 20\%, while \Ourname{} stays at 100\% and 80\%. The explicit 3D geometry lets \Ourname{} complete these spatially constrained tasks.

\FloatBarrier
\section{Conclusion}
\label{sec:conclusion}
We introduced the \emph{kinematic canvas}, a pixel-aligned encoding of camera rays and robot geometry that a world action model predicts jointly with observations and actions, together with agent-centric foveation for static cameras. \Ourname{} applies this as a lightweight post-training recipe that uses no additional data, adds no backbone layers beyond a modality embedding, and takes camera calibration as its only extra supervision. 
It consistently outperforms the matched RGB-only baseline across simulation benchmarks, achieves strong zero-shot performance on a real robot, and remains robust to scene and camera viewpoint changes.
We see Kinvas as a step toward WAMs that reason explicitly about their geometry, with the potential to extend to richer embodiments and training-time camera augmentation.

\clearpage
\newpage
\bibliographystyle{assets/plainnat}
\bibliography{paper}

@article{agarwal2026cosmos,
  title={Cosmos 3: Omnimodal world models for physical {AI}},
  author={Agarwal, Niket and Ali, Arslan and Allen, Jon and Antolini, Martin and Aubame, Adeline and Azzolini, Alisson and Bai, Junjie and Bala, Maciej and Balaji, Yogesh and Bapst, Josh and others},
  journal={arXiv preprint arXiv:2606.02800},
  year={2026}
}

@article{intelligence2025pi05,
  title={$\pi_{0.5}$: a Vision-Language-Action Model with Open-World Generalization},
  author={{Physical Intelligence} and Black, Kevin and Brown, Noah and Darpinian, James and Dhabalia, Karan and Driess, Danny and Esmail, Adnan and Equi, Michael and Finn, Chelsea and Fusai, Niccolo and others},
  journal={arXiv preprint arXiv:2504.16054},
  year={2025}
}

@article{wan2025wan,
  title={Wan: Open and advanced large-scale video generative models},
  author={Wan, Team and Wang, Ang and Ai, Baole and Wen, Bin and Mao, Chaojie and Xie, Chen-Wei and Chen, Di and Yu, Feiwu and Zhao, Haiming and Yang, Jianxiao and others},
  journal={arXiv preprint arXiv:2503.20314},
  year={2025}
}

@article{khazatsky2024droid,
  title={{DROID}: A large-scale in-the-wild robot manipulation dataset},
  author={Khazatsky, Alexander and Pertsch, Karl and Nair, Suraj and Balakrishna, Ashwin and Dasari, Sudeep and Karamcheti, Siddharth and Nasiriany, Soroush and Srirama, Mohan Kumar and Chen, Lawrence Yunliang and Ellis, Kirsty and others},
  journal={arXiv preprint arXiv:2403.12945},
  year={2024}
}

@INPROCEEDINGS{yang2026robolab, 
    AUTHOR    = {Xuning Yang AND Rishit Dagli AND Alex Zook AND Hugo Hadfield AND Ankit Goyal AND Stan Birchfield AND Fabio Ramos AND Jonathan Tremblay}, 
    TITLE     = {{RoboLab}: A High-Fidelity Simulation Benchmark for Analysis of Task Generalist Policies}, 
    BOOKTITLE = {RSS}, 
    YEAR      = {2026}, 
    ADDRESS   = {Sydney, Australia}, 
    MONTH     = {July}, 
    DOI       = {10.15607/RSS.2026.XXII.096} 
}

@article{chen2025robotwin,
  title={{RoboTwin} 2.0: A scalable data generator and benchmark with strong domain randomization for robust bimanual robotic manipulation},
  author={Chen, Tianxing and Chen, Zanxin and Chen, Baijun and Cai, Zijian and Liu, Yibin and Li, Zixuan and Liang, Qiwei and Lin, Xianliang and Ge, Yiheng and Gu, Zhenyu and others},
  journal={arXiv preprint arXiv:2506.18088},
  year={2025}
}

@article{sedlacek2026realm,
  title={{REALM}: A real-to-sim validated benchmark for generalization in robotic manipulation},
  author={Sedlacek, Martin and Yefanov, Pavlo and Ponimatkin, Georgy and Bardhan, Jai and Pilc, Simon and Fourmy, Mederic and Kazakos, Evangelos and Snoek, Cees GM and Sivic, Josef and Petrik, Vladimir},
  journal={IEEE Robotics and Automation Letters},
  year={2026},
  publisher={IEEE}
}

@inproceedings{zheng2026xvla,
  title={{X-VLA}: Soft-prompted transformer as scalable cross-embodiment vision-language-action model},
  author={Zheng, Jinliang and Li, Jianxiong and Wang, Zhihao and Liu, Dongxiu and Kang, Xirui and Feng, Yuchun and Zheng, Yinan and Zou, Jiayin and Chen, Yilun and Zeng, Jia and others},
  booktitle={ICLR},
  volume={2026},
  pages={60580--60606},
  year={2026}
}

@article{ye2026dreamzero,
  title={World action models are zero-shot policies},
  author={Ye, Seonghyeon and Ge, Yunhao and Zheng, Kaiyuan and Gao, Shenyuan and Yu, Sihyun and Kurian, George and Indupuru, Suneel and Tan, You Liang and Zhu, Chuning and Xiang, Jiannan and others},
  journal={arXiv preprint arXiv:2602.15922},
  year={2026}
}

@article{yuan2026fastwam,
  title={{Fast-WAM}: Do world action models need test-time future imagination?},
  author={Yuan, Tianyuan and Dong, Zibin and Liu, Yicheng and Zhao, Hang},
  journal={arXiv preprint arXiv:2603.16666},
  year={2026}
}

@INPROCEEDINGS{li2026lingbotva, 
    AUTHOR    = {Lin Li AND Qihang Zhang AND Yiming Luo AND Shuai Yang AND Ruilin Wang AND Luyao Zhang AND Mingrui Yu AND Zelin Gao AND Nan Xue AND Boyu Zhou AND Xing Zhu AND Mingyu Ding AND Yujun Shen AND Yinghao Xu}, 
    TITLE     = {Causal World Modeling for Robot Control}, 
    BOOKTITLE = {RSS}, 
    YEAR      = {2026}, 
    MONTH     = {July}, 
}

@article{hu2024video,
  title={Video prediction policy: A generalist robot policy with predictive visual representations},
  author={Hu, Yucheng and Guo, Yanjiang and Wang, Pengchao and Chen, Xiaoyu and Wang, Yen-Jen and Zhang, Jianke and Sreenath, Koushil and Lu, Chaochao and Chen, Jianyu},
  journal={arXiv preprint arXiv:2412.14803},
  year={2024}
}

@article{pertsch2025fast,
  title={{FAST}: Efficient action tokenization for vision-language-action models},
  author={Pertsch, Karl and Stachowicz, Kyle and Ichter, Brian and Driess, Danny and Nair, Suraj and Vuong, Quan and Mees, Oier and Finn, Chelsea and Levine, Sergey},
  journal={arXiv preprint arXiv:2501.09747},
  year={2025}
}

@INPROCEEDINGS{black2024pi_0, 
    AUTHOR    = {Kevin Black AND Noah Brown AND Danny Driess AND Adnan Esmail AND Michael Robert Equi AND Chelsea Finn AND Niccolo Fusai AND Lachy Groom AND Karol Hausman AND Brian Ichter AND Szymon Jakubczak AND Tim Jones AND Liyiming Ke AND Sergey Levine AND Adrian Li-Bell AND Mohith Mothukuri AND Suraj Nair AND Karl Pertsch AND Lucy Xiaoyang Shi AND Laura Smith AND James Tanner AND Quan Vuong AND Anna Walling AND Haohuan Wang AND Ury Zhilinsky}, 
    TITLE     = {{$\pi_{0}$}: A Vision-Language-Action Flow Model for General Robot Control}, 
    BOOKTITLE = {RSS}, 
    YEAR      = {2025}, 
}

@inproceedings{wu2024unleashing,
  title={Unleashing large-scale video generative pre-training for visual robot manipulation},
  author={Wu, Hongtao and Jing, Ya and Cheang, Chilam and Chen, Guangzeng and Xu, Jiafeng and Li, Xinghang and Liu, Minghuan and Li, Hang and Kong, Tao},
  booktitle={ICLR},
  volume={2024},
  pages={10641--10662},
  year={2024}
}

@article{chen2026flowwam,
  title={{FlowWAM}: Optical Flow as a Unified Action Representation for World Action Models},
  author={Chen, Yixiang and Li, Peiyan and Xu, Yuan and Ma, Qisen and Yang, Jiabing and Wang, Kai and Yang, Jianhua and An, Dong and Guan, He and Liu, Gaoteng and others},
  journal={arXiv preprint arXiv:2607.13017},
  year={2026}
}

@InProceedings{huang2026pointworld,
    author    = {Huang, Wenlong and Chao, Yu-Wei and Mousavian, Arsalan and Liu, Ming-Yu and Fox, Dieter and Mo, Kaichun and Fei-Fei, Li},
    title     = {{PointWorld}: Scaling {3D} World Models for In-The-Wild Robotic Manipulation},
    booktitle = {CVPR},
    month     = {June},
    year      = {2026},
    pages     = {20765-20779}
}

@article{yu2026maskwam,
  title={{MaskWAM}: Unifying mask prompting and prediction for world-action models},
  author={Yu, Hanyang and Lin, Haitao and Zhang, Jingbo and Zhang, Wenyao and Gu, Chenghao and Li, Heng and Tan, Ping},
  journal={arXiv preprint arXiv:2606.13515},
  year={2026}
}

@inproceedings{bharadhwaj2024track2act,
  title={{Track2Act}: Predicting point tracks from internet videos enables generalizable robot manipulation},
  author={Bharadhwaj, Homanga and Mottaghi, Roozbeh and Gupta, Abhinav and Tulsiani, Shubham},
  booktitle={ECCV},
  pages={306--324},
  year={2024},
  organization={Springer}
}

@article{alzayer2026masked,
  title={Masked Visual Actions for Unified World Modeling},
  author={Alzayer, Hadi and Huang, Wenlong and Chen, Haonan and Luey, Christopher and Zhang, Lvmin and Agrawala, Maneesh and Wetzstein, Gordon and Fei-Fei, Li and Du, Yilun and Wu, Jiajun and others},
  journal={arXiv preprint arXiv:2607.19343},
  year={2026}
}

@article{yan2026flexpi,
  title={Flex-$\pi$: A Multi-Stream World-Action Model with Compute Flexibility},
  author={Yan, Ge and Liu, Jinghao and Fan, Yuzhi and Cai, Lei and Liao, Minwen and Zhang, Jesse and Fox, Dieter},
  journal={arXiv preprint arXiv:2608.10860},
  year={2026}
}

@inproceedings{shridhar2023perceiver,
  title={Perceiver-actor: A multi-task transformer for robotic manipulation},
  author={Shridhar, Mohit and Manuelli, Lucas and Fox, Dieter},
  booktitle={Conference on Robot Learning},
  pages={785--799},
  year={2023},
  organization={PMLR}
}

@article{qu2025spatialvla,
  title={{SpatialVLA}: Exploring spatial representations for visual-language-action model},
  author={Qu, Delin and Song, Haoming and Chen, Qizhi and Yao, Yuanqi and Ye, Xinyi and Ding, Yan and Wang, Zhigang and Gu, JiaYuan and Zhao, Bin and Wang, Dong and others},
  journal={arXiv preprint arXiv:2501.15830},
  year={2025}
}

@article{wu2026oscar,
  title={{OSCAR}: Omni-Embodiment Action-Conditioned World Model for Robotics},
  author={Wu, Zhuoyuan and Gao, Jun},
  journal={arXiv preprint arXiv:2606.04463},
  year={2026}
}

@InProceedings{Xu2026kinema4D,
    author    = {Xu, Mutian and Zhang, Tianbao and Liu, Tianqi and Chen, Zhaoxi and Han, Xiaoguang and Liu, Ziwei},
    title     = {{Kinema4D}: Kinematic {4D} World Modeling for Spatiotemporal Embodied Simulation},
    booktitle = {CVPR Workshops},
    month     = {June},
    year      = {2026},
    pages     = {4495-4500}
}

@article{brohan2023rt,
  title={{RT-2}: Vision-language-action models transfer web knowledge to robotic control},
  author={Brohan, Anthony and Brown, Noah and Carbajal, Justice and Chebotar, Yevgen and Chen, Xi and Choromanski, Krzysztof and Ding, Tianli and Driess, Danny and Dubey, Avinava and Finn, Chelsea and others},
  journal={arXiv preprint arXiv:2307.15818},
  year={2023}
}

@article{kim2024openvla,
  title={{OpenVLA}: An open-source vision-language-action model},
  author={Kim, Moo Jin and Pertsch, Karl and Karamcheti, Siddharth and Xiao, Ted and Balakrishna, Ashwin and Nair, Suraj and Rafailov, Rafael and Foster, Ethan and Lam, Grace and Sanketi, Pannag and others},
  journal={arXiv preprint arXiv:2406.09246},
  year={2024}
}

@article{team2024octo,
  title={Octo: An open-source generalist robot policy},
  author={Team, Octo Model and Ghosh, Dibya and Walke, Homer and Pertsch, Karl and Black, Kevin and Mees, Oier and Dasari, Sudeep and Hejna, Joey and Kreiman, Tobias and Xu, Charles and others},
  journal={arXiv preprint arXiv:2405.12213},
  year={2024}
}

@InProceedings{driess2023palme,
  title = 	 {{PaLM-E}: An Embodied Multimodal Language Model},
  author =       {Driess, Danny and Xia, Fei and Sajjadi, Mehdi S. M. and Lynch, Corey and Chowdhery, Aakanksha and Ichter, Brian and Wahid, Ayzaan and Tompson, Jonathan and Vuong, Quan and Yu, Tianhe and Huang, Wenlong and Chebotar, Yevgen and Sermanet, Pierre and Duckworth, Daniel and Levine, Sergey and Vanhoucke, Vincent and Hausman, Karol and Toussaint, Marc and Greff, Klaus and Zeng, Andy and Mordatch, Igor and Florence, Pete},
  booktitle = 	 {ICML},
  pages = 	 {8469--8488},
  year = 	 {2023},
  volume = 	 {202},
  series = 	 {Proceedings of Machine Learning Research},
  month = 	 {23--29 Jul},
  publisher =    {PMLR},
}

@article{bjorck2025gr00t,
  title={{GR00T N1}: An open foundation model for generalist humanoid robots},
  author={Bjorck, Johan and Casta{\~n}eda, Fernando and Cherniadev, Nikita and Da, Xingye and Ding, Runyu and Fan, Linxi and Fang, Yu and Fox, Dieter and Hu, Fengyuan and Huang, Spencer and others},
  journal={arXiv preprint arXiv:2503.14734},
  year={2025}
}

@article{shukor2025smolvla,
  title={{SmolVLA}: A vision-language-action model for affordable and efficient robotics},
  author={Shukor, Mustafa and Aubakirova, Dana and Capuano, Francesco and Kooijmans, Pepijn and Palma, Steven and Zouitine, Adil and Aractingi, Michel and Pascal, Caroline and Russi, Martino and Marafioti, Andres and others},
  journal={arXiv preprint arXiv:2506.01844},
  year={2025}
}

@inproceedings{liu2025rdt,
  title={{RDT-1B}: a diffusion foundation model for bimanual manipulation},
  author={Liu, Songming and Wu, Lingxuan and Li, Bangguo and Tan, Hengkai and Chen, Huayu and Wang, Zhengyi and Xu, Ke and Su, Hang and Zhu, Jun},
  booktitle={ICLR},
  volume={2025},
  pages={29982--30009},
  year={2025}
}

@article{du2023learning,
  title={Learning universal policies via text-guided video generation},
  author={Du, Yilun and Yang, Sherry and Dai, Bo and Dai, Hanjun and Nachum, Ofir and Tenenbaum, Josh and Schuurmans, Dale and Abbeel, Pieter},
  journal={NeurIPS},
  volume={36},
  pages={9156--9172},
  year={2023}
}

@article{cheang2024gr,
  title={{GR-2}: A generative video-language-action model with web-scale knowledge for robot manipulation},
  author={Cheang, Chi-Lam and Chen, Guangzeng and Jing, Ya and Kong, Tao and Li, Hang and Li, Yifeng and Liu, Yuxiao and Wu, Hongtao and Xu, Jiafeng and Yang, Yichu and others},
  journal={arXiv preprint arXiv:2410.06158},
  year={2024}
}

@article{cen2025worldvla,
  title={{WorldVLA}: Towards autoregressive action world model},
  author={Cen, Jun and Yu, Chaohui and Yuan, Hangjie and Jiang, Yuming and Huang, Siteng and Guo, Jiayan and Li, Xin and Song, Yibing and Luo, Hao and Wang, Fan and others},
  journal={arXiv preprint arXiv:2506.21539},
  year={2025}
}

@inproceedings{zhang2026dreamvla,
 author = {Zhang, Wenyao and Liu, Hongsi and Qi, Zekun and Wang, Yunnan and Yu, XinQiang and Zhang, Jiazhao and Dong, Runpei and He, Jiawei and Wang, He and Zhang, Zhizheng and Yi, Li and Zeng, Wenjun and Jin, Xin},
 booktitle = {NeurIPS},
 pages = {24195--24228},
 title = {{DreamVLA}: A Vision-Language-Action Model Dreamed with Comprehensive World Knowledge},
 year = {2025}
}

@inproceedings{ni2026gigaworld,
  title={{GigaWorld-Policy}: An efficient action-centered world--action model},
  author={Ni, Chaojun and Zhou, Xinyu and Zhou, Yukun and Liu, Jingyu and Wang, Xiaofeng and Zhu, Zheng and Wang, Yang and Deng, Qiuping and Ye, Yun and Li, Hao and others},
  booktitle={ECCV},
  pages={315--333},
  year={2026},
  organization={Springer}
}

@article{guo2026video,
  title={Video Prediction Policy 2: Predict Better, Act Better},
  author={Guo, Yanjiang and Yan, Haodong and Zhong, Zhide and Zhang, Zhongru and Yang, Qingyuan and Lu, Qingzhou and Chen, Xiaoyu and Wang, Yen-Jen and Deng, Shuying and Yang, Chenghan and others},
  journal={arXiv preprint arXiv:2610.10270},
  year={2026}
}

@inproceedings{kim2026cosmospolicy,
  title={Cosmos Policy: Fine-Tuning Video Models for Visuomotor Control and Planning},
  author={Kim, Moo Jin and Gao, Yihuai and Lin, Tsung-Yi and Lin, Yen-Chen and Ge, Yunhao and Lam, Grace and Liang, Percy and Song, Shuran and Liu, Ming-Yu and Finn, Chelsea and Gu, Jinwei},
  booktitle={ICLR},
  year={2026}
}

@article{liang2025video,
  title={Video generators are robot policies},
  author={Liang, Junbang and Tokmakov, Pavel and Liu, Ruoshi and Sudhakar, Sruthi and Shah, Paarth and Ambrus, Rares and Vondrick, Carl},
  journal={arXiv preprint arXiv:2508.00795},
  year={2025}
}

@INPROCEEDINGS{pai2025mimic, 
    AUTHOR    = {Jonas Pai AND Liam Achenbach AND Oliver Sanchez AND Stefanos Charalambous AND Victoriano Montesinos AND Benedek Forrai AND Oier Mees AND Elvis Nava}, 
    TITLE     = {mimic-video: Video-Action Models for Generalizable Robot Control Beyond {VLAs}}, 
    BOOKTITLE = {RSS}, 
    YEAR      = {2026}, 
}

@article{wang2026openwam,
  title={{OpenWAM}: An open, modular exploration towards systematic world-action model pretraining},
  author={Wang, Yuran and Huang, Siqiao and Li, Mingleyang and Zhang, Chenhao and Liang, Jiaqi and Jin, Weiyang and Chen, Yue and Chi, Xuemin and Zhou, Donghao and Yu, Qize and others},
  journal={arXiv preprint arXiv:2609.07398},
  year={2026}
}

@article{wang2023mimicplay,
  title={{MimicPlay}: Long-horizon imitation learning by watching human play},
  author={Wang, Chen and Fan, Linxi and Sun, Jiankai and Zhang, Ruohan and Fei-Fei, Li and Xu, Danfei and Zhu, Yuke and Anandkumar, Anima},
  journal={arXiv preprint arXiv:2302.12422},
  year={2023}
}

@article{ze20243dp,
  title={{3D} diffusion policy: Generalizable visuomotor policy learning via simple {3D} representations},
  author={Ze, Yanjie and Zhang, Gu and Zhang, Kangning and Hu, Chenyuan and Wang, Muhan and Xu, Huazhe},
  journal={arXiv preprint arXiv:2403.03954},
  year={2024}
}

@article{yuan2026qwenrobomanip,
  title={{Qwen-RobotManip} technical report: Alignment unlocks scale for robotic manipulation foundation models},
  author={Yuan, Haoqi and Liang, Zhixuan and Chen, Anzhe and Wang, Ye and Li, Haoyang and Lin, Pei and Huang, Yiyang and Lei, Zixing and Zhang, Tong and Zhang, Jiazhao and others},
  journal={arXiv preprint arXiv:2606.17846},
  year={2026}
}

@inproceedings{chen2025vidbot,
  author    = {Chen, Hanzhi and Sun, Boyang and Zhang, Anran and Pollefeys, Marc and Leutenegger, Stefan},
  title     = {{VidBot}: Learning Generalizable {3D} Actions from In-the-Wild {2D} Human Videos for Zero-Shot Robotic Manipulation},
  booktitle = {CVPR},
  pages     = {27661--27672},
  year      = {2025}
}

@article{zhang2025actron3d,
  title={{Actron3D}: Learning Actionable Neural Functions from Videos for Transferable Robotic Manipulation},
  author={Zhang, Anran and Chen, Hanzhi and Burkhardt, Yannick and Zhong, Yao and Betz, Johannes and Oleynikova, Helen and Leutenegger, Stefan},
  journal={arXiv preprint arXiv:2510.12971},
  year={2025}
}

@article{chen2026robot,
  title={Robot Self-Improvement via Human-Video Dynamics Models},
  author={Chen, Hanzhi and Zhang, Anran and Schaefer, Simon and Chen, Kejia and Chen, Shi and Cremers, Daniel and Mees, Oier and Leutenegger, Stefan},
  journal={arXiv preprint arXiv:2606.21406},
  year={2026}
}

@inproceedings{ko2024learning,
  title={Learning to act from actionless videos through dense correspondences},
  author={Ko, Po-Chen and Mao, Jiayuan and Du, Yilun and Sun, Shao-Hua and Tenenbaum, Joshua B},
  booktitle={ICLR},
  volume={2024},
  pages={40938--40958},
  year={2024}
}

@misc{wen2023any,
      title={Any-point Trajectory Modeling for Policy Learning},
      author={Chuan Wen and Xingyu Lin and John So and Kai Chen and Qi Dou and Yang Gao and Pieter Abbeel},
      year={2023},
      eprint={2401.00025},
      archivePrefix={arXiv},
      primaryClass={cs.RO}
}

@InProceedings{chen2025g3flow,
    author    = {Chen, Tianxing and Mu, Yao and Liang, Zhixuan and Chen, Zanxin and Peng, Shijia and Chen, Qiangyu and Xu, Mingkun and Hu, Ruizhen and Zhang, Hongyuan and Li, Xuelong and Luo, Ping},
    title     = {{G3Flow}: Generative {3D} Semantic Flow for Pose-aware and Generalizable Object Manipulation},
    booktitle = {CVPR},
    month     = {June},
    year      = {2025},
    pages     = {1735-1744}
}

@inproceedings{xu2024flow,
 author = {Mengda Xu and Zhenjia Xu and Yinghao Xu and Cheng Chi and Gordon Wetzstein and Manuela Veloso and Shuran Song},
 booktitle = {CoRL},
 title = {Flow as the Cross-domain Manipulation Interface},
 year = {2024}
}

@article{yang2025egovla,
  title={{EgoVLA}: Learning Vision-Language-Action Models from Egocentric Human Videos},
  author={Yang, Ruihan and Yu, Qinxi and Wu, Yecheng and Yan, Rui and Li, Borui and Cheng, An-Chieh and Zou, Xueyan and Fang, Yunhao and Cheng, Xuxin and Qiu, Ri-Zhao and others},
  journal={arXiv preprint arXiv:2507.12440},
  year={2025}
}

@inproceedings{bahety2024screwmimic,
  title={{ScrewMimic}: Bimanual Imitation from Human Videos with Screw Space Projection},
  author={Bahety, Arpit and Mandikal, Priyanka and Abbatematteo, Ben and Mart{\'\i}n-Mart{\'\i}n, Roberto},
  booktitle={RSS},
  year={2024}
}

@inproceedings{li2026scalable,
  title={Scalable vision-language-action model pretraining for robotic manipulation with real-life human activity videos},
  author={Li, Qixiu and Deng, Yu and Liang, Yaobo and Luo, Lin and Zhou, Lei and Yao, Chengtang and Zeng, Lingqi and Feng, Zhiyuan and Liang, Huizhi and Xu, Sicheng and others},
  booktitle={ICRA},
  pages={6303--6310},
  year={2026},
  organization={IEEE}
}

@inproceedings{
lipman2022flow,
title={Flow Matching for Generative Modeling},
author={Yaron Lipman and Ricky T. Q. Chen and Heli Ben-Hamu and Maximilian Nickel and Matthew Le},
booktitle={ICLR},
year={2023},
}

@inproceedings{jang2026raxel,
  title={Rays as Pixels: Learning A Joint Distribution of Videos and Camera Trajectories},
  author={Jang, Wonbong and Liu, Shikun and Sanyal, Soubhik and Perez, Juan Camilo and Ng, Kam Woh and Agrawal, Sanskar and Perez-Rua, Juan-Manuel and Douratsos, Yiannis and Xiang, Tao},
  booktitle={ICML},
  year={2026}
}

@article{sitzmann2021light,
  title={Light field networks: Neural scene representations with single-evaluation rendering},
  author={Sitzmann, Vincent and Rezchikov, Semon and Freeman, Bill and Tenenbaum, Josh and Durand, Fredo},
  journal={NeurIPS},
  volume={34},
  pages={19313--19325},
  year={2021}
}

@article{zhen2026actionimages,
  title={Action Images: End-to-End Policy Learning via Multiview Video Generation},
  author={Zhen, Haoyu and Gao, Zixian and Sun, Qiao and Zhao, Yilin and Yang, Yuncong and Du, Yilun and Guo, Pengsheng and Wang, Tsun-Hsuan and Qiao, Yi-Ling and Gan, Chuang},
  journal={arXiv preprint arXiv:2604.06168},
  year={2026}
}

@inproceedings{bai2025recammaster,
  title={{ReCamMaster}: Camera-controlled generative rendering from a single video},
  author={Bai, Jianhong and Xia, Menghan and Fu, Xiao and Wang, Xintao and Mu, Lianrui and Cao, Jinwen and Liu, Zuozhu and Hu, Haoji and Bai, Xiang and Wan, Pengfei and others},
  booktitle={ICCV},
  pages={14834--14844},
  year={2025},
  organization={IEEE}
}

@inproceedings{jiang2026you,
  title={Do you know where your camera is? {V}iew-invariant policy learning with camera conditioning},
  author={Jiang, Tianchong and Ji, Jingtian and Tan, Xiangshan and Fang, Jiading and Bhattad, Anand and Guizilini, Vitor and Walter, Matthew R},
  booktitle={ICRA},
  pages={3728--3735},
  year={2026},
  organization={IEEE}
}

@inproceedings{he2025cameractrl,
  title={{CameraCtrl}: Enabling camera control for video diffusion models},
  author={He, Hao and Xu, Yinghao and Guo, Yuwei and Wetzstein, Gordon and Dai, Bo and Li, Hongsheng and Yang, Ceyuan},
  booktitle={ICLR},
  volume={2025},
  pages={100433--100464},
  year={2025}
}

@inproceedings{wang2024motionctrl,
  title={{MotionCtrl}: A unified and flexible motion controller for video generation},
  author={Wang, Zhouxia and Yuan, Ziyang and Wang, Xintao and Li, Yaowei and Chen, Tianshui and Xia, Menghan and Luo, Ping and Shan, Ying},
  booktitle={ACM SIGGRAPH 2024 Conference Papers},
  pages={1--11},
  year={2024}
}

@article{chen2026bridgev2w,
  title={{BridgeV2W}: Bridging video generation models to embodied world models via embodiment masks},
  author={Chen, Yixiang and Li, Peiyan and Yang, Jiabing and He, Keji and Wu, Xiangnan and Xu, Yuan and Wang, Kai and Liu, Jing and Liu, Nianfeng and Huang, Yan and others},
  journal={arXiv preprint arXiv:2602.03793},
  year={2026}
}

@article{mittal2025isaac,
  title={{Isaac Lab}: A {GPU}-accelerated simulation framework for multi-modal robot learning},
  author={Mittal, Mayank and Roth, Pascal and Tigue, James and Richard, Antoine and Zhang, Octi and Du, Peter and Serrano-Munoz, Antonio and Yao, Xinjie and Zurbr{\"u}gg, Ren{\'e} and Rudin, Nikita and others},
  journal={arXiv preprint arXiv:2511.04831},
  year={2025}
}

@misc{NVIDIA_Isaac_Sim,
  author = {{NVIDIA}},
  title  = {{Isaac Sim}},
  year   = {2026},
  url    = {https://github.com/isaac-sim/IsaacSim},
  note   = {Version 6.0.1}
}

@inproceedings{xiang2020sapien,
  title={{SAPIEN}: A simulated part-based interactive environment},
  author={Xiang, Fanbo and Qin, Yuzhe and Mo, Kaichun and Xia, Yikuan and Zhu, Hao and Liu, Fangchen and Liu, Minghua and Jiang, Hanxiao and Yuan, Yifu and Wang, He and others},
  booktitle={CVPR},
  pages={11094--11104},
  year={2020},
  organization={IEEE}
}

@article{wang2026mvista,
  title={{MVISTA-4D}: View-consistent {4D} world model with test-time action inference for robotic manipulation},
  author={Wang, Jiaxu and Jiang, Yicheng and He, Tianlun and Sun, Jingkai and Zhang, Qiang and Cao, Jiahang and Gan, Zesen and Sun, Mingyuan and Shao, Qiming and Yue, Xiangyu},
  journal={arXiv preprint arXiv:2602.09878},
  year={2026}
}

@article{hu2026bagelvla,
  title={{BagelVLA}: Enhancing long-horizon manipulation via interleaved vision-language-action generation},
  author={Hu, Yucheng and Zhang, Jianke and Luo, Yuanfei and Guo, Yanjiang and Chen, Xiaoyu and Sun, Xinshu and Feng, Kun and Lu, Qingzhou and Chen, Sheng and Zhang, Yangang and others},
  journal={arXiv preprint arXiv:2602.09849},
  year={2026}
}

@article{zhang2026imagewam,
  title={{ImageWAM}: Do World Action Models Really Need Video Generation, or Just Image Editing?},
  author={Zhang, Yuyang and Zhang, Wenyao and Qi, Zekun and Zhang, He and Lin, Haitao and Zhang, Jingbo and Mu, Yao and Yang, Xiaokang and Zeng, Wenjun and Jin, Xin},
  journal={arXiv preprint arXiv:2606.19531},
  year={2026}
}

@inproceedings{li2026spatialforcing,
  title={Spatial forcing: Implicit spatial representation alignment for vision-language-action model},
  author={Li, Fuhao and Song, Wenxuan and Zhao, Han and Wang, Jingbo and Ding, Pengxiang and Wang, Donglin and Zeng, Long and Li, Haoang},
  booktitle={ICLR},
  volume={2026},
  pages={132324--132345},
  year={2026}
}

@article{shi2026atomicwam,
  title={{Atomic-WAM}: Execution-Grounded Atomic-Motion Reasoning for World Action Models},
  author={Shi, Shijun and Liu, Zhe and Hou, Zhi and Chen, Yinan and Zhang, Tao and Hu, Kai and Liu, Yong and Zhang, Jiangning},
  journal={arXiv preprint arXiv:2610.20157},
  year={2026}
}

@misc{blackforestlabs2026flux3action,
    author       = {{Black Forest Labs}},
    title        = {{FLUX 3 Action}: A {7B} World Action Model for Robot Control},
    year         = {2026},
    month        = sep,
    howpublished = {\url{https://bfl.ai/models/flux-3-action}},
    note         = {Accessed: November 16, 2026}
  }

@article{chen2026uniwam,
  title={{UniWAM}: Unified world-action model},
  author={Chen, Jiayi and Song, Wenxuan and Wang, Jingbo and Zhou, Shuai and Gong, Xicheng and Fan, Zehua and Zhou, Ziyang and Yan, Haodong and Li, Fuhao and Yu, Qize and others},
  journal={arXiv preprint arXiv:2610.02054},
  year={2026}
}

@article{team2026gigabrain,
  title={{GigaBrain-0.7}: Scaling embodied foundation models to emergent capabilities with a three-system architecture},
  author={Team, GigaBrain and Ye, Angen and Sun, Axiang and Jin, Can and Cheng, Chenxi and Shi, Chong and Shang, Dengke and Zhang, Dingqian and Huang, Guan and Wang, Guangqiang and others},
  journal={arXiv preprint arXiv:2608.15875},
  year={2026}
}

@inproceedings{zhang2025spatial,
  title={From spatial to actions: Grounding vision-language-action model in spatial foundation priors},
  author={Zhang, Zhengshen and Li, Hao and Dai, Yalun and Zhu, Zhengbang and Zhou, Lei and Liu, Chenchen and Wang, Dong and Tay, Francis EH and Chen, Sijin and Liu, Ziwei and others},
  booktitle={ICLR},
  year={2025}
}

@article{wilcox2025adapt3r,
  title={{Adapt3R}: Adaptive {3D} scene representation for domain transfer in imitation learning},
  author={Wilcox, Albert and Ghanem, Mohamed and Moghani, Masoud and Barroso, Pierre and Joffe, Benjamin and Garg, Animesh},
  journal={arXiv preprint arXiv:2503.04877},
  year={2025}
}

@article{zhen20243dvla,
  title={{3D-VLA}: A {3D} vision-language-action generative world model},
  author={Zhen, Haoyu and Qiu, Xiaowen and Chen, Peihao and Yang, Jincheng and Yan, Xin and Du, Yilun and Hong, Yining and Gan, Chuang},
  journal={arXiv preprint arXiv:2403.09631},
  year={2024}
}

@inproceedings{shen2026videovla,
 author = {Shen, Yichao and Wei, Fangyun and Du, Zhiying and Liang, Yaobo and Lu, Yan and Yang, Jiaolong and Zheng, Nanning and Guo, Baining},
 booktitle = {NeurIPS},
 pages = {95597--95621},
 title = {{VideoVLA}: Video Generators Can Be Generalizable Robot Manipulators},
 year = {2025}
}

@inproceedings{goyal2023rvt,
  title={{RVT}: Robotic view transformer for {3D} object manipulation},
  author={Goyal, Ankit and Xu, Jie and Guo, Yijie and Blukis, Valts and Chao, Yu-Wei and Fox, Dieter},
  booktitle={Conference on Robot Learning},
  pages={694--710},
  year={2023},
  organization={PMLR}
}

@article{ke20243ddiffuseractor,
  title={{3D} diffuser actor: Policy diffusion with {3D} scene representations},
  author={Ke, Tsung-Wei and Gkanatsios, Nikolaos and Fragkiadaki, Katerina},
  journal={arXiv preprint arXiv:2402.10885},
  year={2024}
}

@InProceedings{act3d,
  title = 	 {{Act3D}: {3D} Feature Field Transformers for Multi-Task Robotic Manipulation},
  author =       {Gervet, Theophile and Xian, Zhou and Gkanatsios, Nikolaos and Fragkiadaki, Katerina},
  booktitle = 	 {Conference on Robot Learning},
  pages = 	 {3949--3965},
  year = 	 {2023},
  volume = 	 {229},
  series = 	 {Proceedings of Machine Learning Research},
}

@article{yang2023learning,
  title={Learning interactive real-world simulators},
  author={Yang, Mengjiao and Du, Yilun and Ghasemipour, Kamyar and Tompson, Jonathan and Schuurmans, Dale and Abbeel, Pieter},
  journal={arXiv preprint arXiv:2310.06114},
  year={2023}
}

@article{tian2024view,
  title={View-invariant policy learning via zero-shot novel view synthesis},
  author={Tian, Stephen and Wulfe, Blake and Sargent, Kyle and Liu, Katherine and Zakharov, Sergey and Guizilini, Vitor and Wu, Jiajun},
  journal={arXiv preprint arXiv:2409.03685},
  year={2024}
}

@article{xu2024camco,
  title={{CamCo}: Camera-controllable {3D}-consistent image-to-video generation},
  author={Xu, Dejia and Nie, Weili and Liu, Chao and Liu, Sifei and Kautz, Jan and Wang, Zhangyang and Vahdat, Arash},
  journal={arXiv preprint arXiv:2406.02509},
  year={2024}
}

@article{huang2023voxposer,
  title={{VoxPoser}: Composable {3D} value maps for robotic manipulation with language models},
  author={Huang, Wenlong and Wang, Chen and Zhang, Ruohan and Li, Yunzhu and Wu, Jiajun and Fei-Fei, Li},
  journal={arXiv preprint arXiv:2307.05973},
  year={2023}
}

@INPROCEEDINGS{rvt2, 
    AUTHOR    = {Ankit Goyal AND Valts Blukis AND Jie Xu AND Yijie Guo AND Yu-Wei Chao AND Dieter Fox}, 
    TITLE     = {{RVT-2}: Learning Precise Manipulation from Few Demonstrations}, 
    BOOKTITLE = {RSS}, 
    YEAR      = {2024}, 
    MONTH     = {July}, 
}

@article{huang2024rekep,
  title={{ReKep}: Spatio-temporal reasoning of relational keypoint constraints for robotic manipulation},
  author={Huang, Wenlong and Wang, Chen and Li, Yunzhu and Zhang, Ruohan and Fei-Fei, Li},
  journal={arXiv preprint arXiv:2409.01652},
  year={2024}
}

@article{lei2026world,
  title={World Motion Models: Flexible Sequence Modeling of {SE(3)} Trajectories},
  author={Lei, Jiahui and Wang, Qianqian and Darrell, Trevor and Kanazawa, Angjoo},
  journal={arXiv preprint arXiv:2610.01742},
  year={2026}
}

@inproceedings{bi2026motus,
  title={Motus: A unified latent action world model},
  author={Bi, Hongzhe and Tan, Hengkai and Xie, Shenghao and Wang, Zeyuan and Huang, Shuhe and Liu, Haitian and Zhao, Ruowen and Feng, Yao and Xiang, Chendong and Rong, Yinze and others},
  booktitle={Proceedings of the IEEE/CVF Conference on Computer Vision and Pattern Recognition},
  pages={35101--35113},
  year={2026}
}

@article{chen2026abot,
  title={{ABot-M0.5}: Unified mobility-and-manipulation world action model},
  author={Chen, Ronghan and Yang, Yandan and Tang, Zuojin and Huo, Dongjie and Lin, Tong and Wu, Haoning and Liu, Haoyun and Chen, Yuzhi and Zheng, Lulu and Yuan, Botai and others},
  journal={arXiv preprint arXiv:2607.00678},
  year={2026}
}

@article{bai2026ioi,
  title={{IOI}: Decoupling Kinematics and Physics for Interactive World Models},
  author={Bai, Chengyu and Jia, Peidong and Guo, Tiecheng and Wang, Yukai and Ma, Rui and Zhao, Fangyuan and Fan, Chunkai and Wei, Xiaobao and Chen, Jintao and Wang, Hao and others},
  journal={arXiv preprint arXiv:2606.23296},
  year={2026}
}

@article{jangir2026doppel,
  title={Render the Robot, Generate the World: One Video World Model Across Embodiments},
  author={Jangir, Yash and Mirakhor, Karan and Zabounidis, Renos and Irshad, Muhammad Zubair and Zakharov, Sergey and Bisk, Yonatan and Bharadhwaj, Homanga},
  journal={arXiv preprint arXiv:2611.24925},
  year={2026}
}

@article{kim2026rofacto,
  title={Robot-factored world models via robot rendering},
  author={Kim, Byungjun and Kim, Taeksoo and Cha, Hyunsoo and Joo, Hanbyul},
  journal={arXiv preprint arXiv:2607.22535},
  year={2026}
}

@article{zhang2026world,
  title={World Action Modeling with Progressive Visual Planning},
  author={Zhang, Fei and An, Zhaochong and Frost, Duncan and Wang, Yikai and Liu, Pengfei and Zhang, Ya and Drozdzal, Michal and Bar, Amir},
  journal={arXiv preprint arXiv:2610.02508},
  year={2026}
}

@article{an2026navawam,
  title={Native action-prior learning from videos for world action models},
  author={An, Zhaochong and Zhang, Fei and Jia, Menglin and Frost, Duncan and Zhou, Zijian and Wang, Yikai and Wang, Xudong and Patel, Aditya and Zeng, Belinda and Xiang, Tao and others},
  journal={arXiv preprint arXiv:2610.03391},
  year={2026}
}

@article{yang2026vlact,
  title={Beyond data scaling: Representation-centric continued pre-training for vision-language-action models},
  author={Yang, Senqiao and Wang, Chengyao and Chen, Yuxin and Wang, Zixuan and Tang, Longxiang and Gui, Haokun and Ye, Jinhui and Lu, Changsheng and Wu, Xiaoyang and Zhu, Mingkang and others},
  journal={arXiv preprint arXiv:2608.27550},
  year={2026}
}

\clearpage
\newpage
\beginappendix
\suppressfloats[t]
\setcounter{figure}{0}
\setcounter{table}{0}
\renewcommand{\thefigure}{S\arabic{figure}}
\renewcommand{\thetable}{S\arabic{table}}
\renewcommand{\theHfigure}{S\arabic{figure}}
\renewcommand{\theHtable}{S\arabic{table}}
\noindent This appendix provides additional details and results that support the main paper, organized as follows:
\begin{itemize}
    \item \Cref{sec:app_alignment}: video--action--canvas consistency, between the predicted video and the predicted canvas and between the predicted actions and the predicted video.
    \item \Cref{sec:app_additional}: additional results, including RoboTwin trained on all demonstrations, full-arm versus gripper-only canvases, the RoboLab ablation by category, and real-world rollouts.
    \item \Cref{sec:app_impl}: implementation and training details, including camera calibration and data processing, the canvas encoding and multi-view layout, and the training and inference configuration.
    \item \Cref{sec:app_eval}: evaluation protocols for the simulator benchmarks (RoboLab, REALM, RoboTwin, random exterior cameras) and the real robot, including inference time.
    \item \Cref{sec:app_failures_limits}: limitations and future work.
\end{itemize}

\section{Video--Action--Canvas Consistency}
\label{sec:app_alignment}
\begin{figure*}[t]
    \centering
    \includegraphics[width=\textwidth]{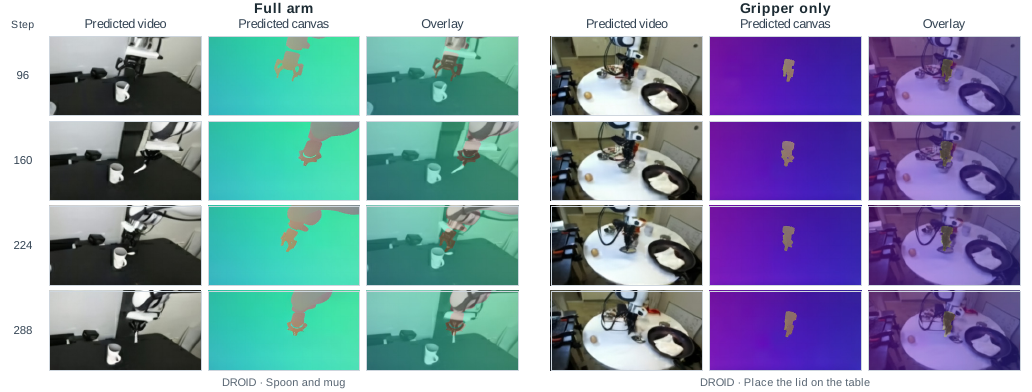}
    \caption{\textbf{Video--canvas consistency on DROID validation episodes.} Left: full-arm canvas on a spoon-and-mug episode; right: gripper-only canvas on a lid-placement episode, each generated by its respective model (10k-iteration EMA checkpoint, 16 denoising steps). Each row shows an independent 32-step terminal prediction reconditioned at episode steps 64, 128, 192, and 256, displaying the predicted RGB frame, predicted canvas, and their unshifted 50\% overlay.}
    \label{fig:app_prediction_consistency}
\end{figure*}

\begin{figure*}[t]
\centering
\includegraphics[width=\textwidth]{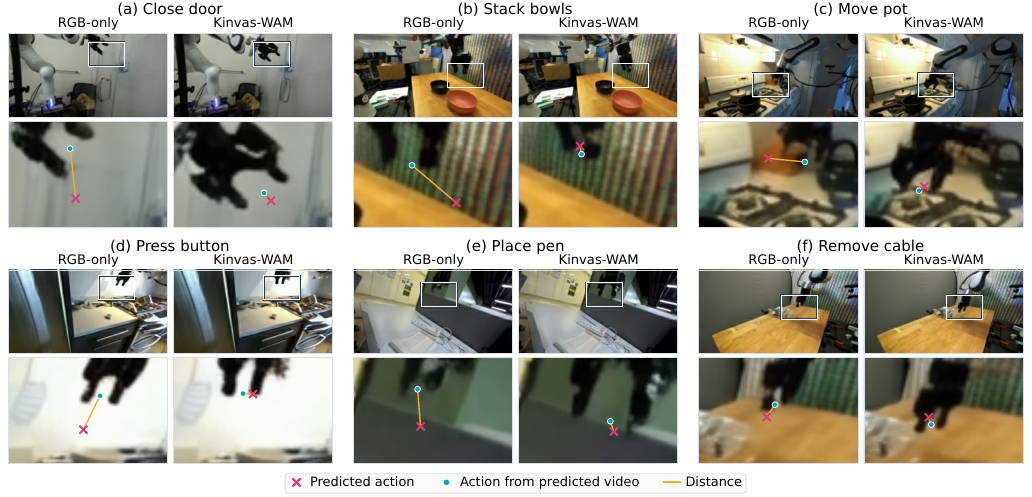}
\caption{\textbf{Action--video alignment on six DROID examples.} Both models are evaluated without agent-centric foveation. Magenta crosses mark grasp centers projected from predicted actions, cyan circles mark grasp centers estimated in the generated video, and yellow segments show the discrepancy between them. Rows two and four show enlarged crops of the gripper region. Across all examples, \Ourname{} yields visibly smaller discrepancies (shorter yellow segments) than the RGB-only baseline.}
\label{fig:six-action-video-four-rows}
\end{figure*}

To check whether the jointly generated outputs remain coherent and describe the same motion, we qualitatively inspect two pairs of predicted streams: the predicted video alongside the predicted canvas (\Cref{fig:app_prediction_consistency}), and the predicted actions alongside the predicted video (\Cref{fig:six-action-video-four-rows}).

\vspace{0.5em}
\mypara{Video--canvas consistency}
Across jointly generated rollouts, the predicted kinematic canvas closely tracks the synthesized robot geometry in both full-arm and gripper-only configurations (\Cref{fig:app_prediction_consistency}). Even 32 control steps ahead, the predicted robot surface aligns cleanly with the generated RGB frames without spatial drift between the two streams.

\vspace{0.5em}
\mypara{Action--video consistency}
To verify that predicted actions match the generated visual motion, we project the grasp center from the predicted joint actions into the camera view and compare it against the gripper center in the generated video (\Cref{fig:six-action-video-four-rows}). Compared to the RGB-only baseline, \Ourname{} consistently yields a smaller offset between the two centers, indicating tighter geometric agreement between its action and video predictions.

\section{Additional Results and Ablations}
\label{sec:app_additional}

\mypara{RoboTwin Training on All Demonstrations}
Trained on all demonstrations (\Cref{tab:robotwin-all}), \Ourname{} improves task success over the RGB-only baseline from 90.58\% to 93.06\% on clean environments and from 90.76\% to 93.28\% under domain randomization.
\begin{table}[t]
\centering
\footnotesize
\setlength{\tabcolsep}{4pt}
\begin{tabular}{@{}lccc@{}}
\toprule
Method & Clean & Randomized & Avg. \\
\midrule
\rowcolor{groupgray}
\multicolumn{4}{@{}l}{\emph{VLA}} \\
X-VLA~\cite{zheng2026xvla}                    & 72.80 & 72.84 & 72.82 \\
$\pi_{0.5}$~\cite{intelligence2025pi05}              & 82.70 & 76.80 & 79.75 \\
Qwen-RobotManip~\cite{yuan2026qwenrobomanip}          & 93.70 & 94.00 & 93.85 \\
\midrule
\rowcolor{groupgray}
\multicolumn{4}{@{}l}{\emph{WAM}} \\
Motus~\cite{bi2026motus}                    & 88.66 & 87.02 & 87.84 \\
Fast-WAM~\cite{yuan2026fastwam}                 & 91.90 & 91.80 & 91.85 \\
OpenWAM-$\alpha$~\cite{wang2026openwam}         & 93.74 & 93.46 & 93.60 \\
ABot-M0.5~\cite{chen2026abot}                & 94.00 & 94.20 & 94.10 \\
Flex-$\pi$~\cite{yan2026flexpi}                & \textbf{94.30} & \textbf{94.80} & \textbf{94.40} \\
\midrule
\rowcolor{groupgray}
\multicolumn{4}{@{}l}{\emph{Ours}} \\
RGB-only                 & 90.58 & 90.76 & 90.67 \\
\Ourname{}               & 93.06 & 93.28 & 93.17 \\
\bottomrule
\end{tabular}
\caption{\textbf{Success rates (\%) on RoboTwin~2.0 when training on all demonstrations.} \Ourname{} outperforms the RGB-only baseline across both clean and randomized evaluations while remaining competitive with prior methods. Baseline results are from OpenWAM-$\alpha$~\cite{wang2026openwam}.}
\label{tab:robotwin-all}
\end{table}

\begin{figure*}[t]
    \centering
    \includegraphics[width=\textwidth]{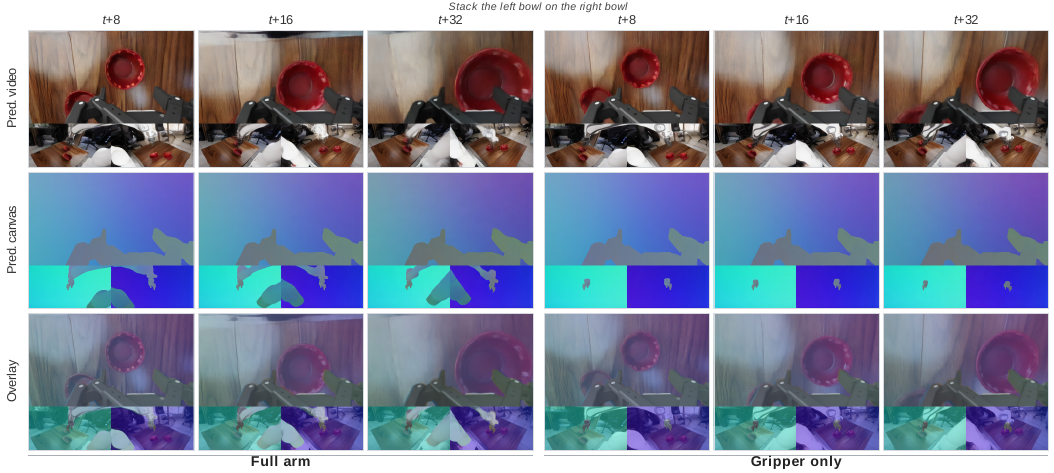}
    \caption{\textbf{Full-arm versus gripper-only canvas predictions.} On a RoboLab bowl-stacking episode, the full-arm canvas fills much of each view with the arm, while the gripper-only canvas marks only the end effector and leaves the camera ray field visible. The gripper-only variant is the one \Ourname{} uses, and it scores higher on RoboLab (\Cref{tab:app_fullarm_gripper}).}
    \label{fig:app_fullarm_gripper_predictions}
\end{figure*}

\vspace{0.5em}
\mypara{Full-arm versus Gripper-only Canvases}
We compare \Ourname{}'s default gripper-only canvas against a full-arm variant with all other settings fixed. On RoboLab-120, gripper-only rendering achieves a higher success rate (\Cref{tab:app_fullarm_gripper}). As shown in \Cref{fig:app_fullarm_gripper_predictions}, rendering the full arm overwrites background camera rays across large regions of the static view, whereas restricting geometry to the gripper preserves multi-view ray context while still anchoring the end-effector.

\begin{table}[t]
    \centering
    \footnotesize
    \setlength{\tabcolsep}{6pt}
    \begin{tabular}{@{}lcc@{}}
    \toprule
    Canvas geometry & SR & Avg score \\
    \midrule
    Full arm & 41.5 & 54.9 \\
    Gripper-only (\Ourname{}) & \textbf{44.5} & \textbf{59.0} \\
    \bottomrule
    \end{tabular}
    \caption{\textbf{Full-arm versus gripper-only canvas geometry on RoboLab-120.} Restricting the rendered geometry to the gripper (\Ourname{}) achieves higher task success than rendering the full arm.}
    \label{tab:app_fullarm_gripper}
\end{table}

\begin{figure*}[t]
    \centering
    \includegraphics[width=\textwidth]{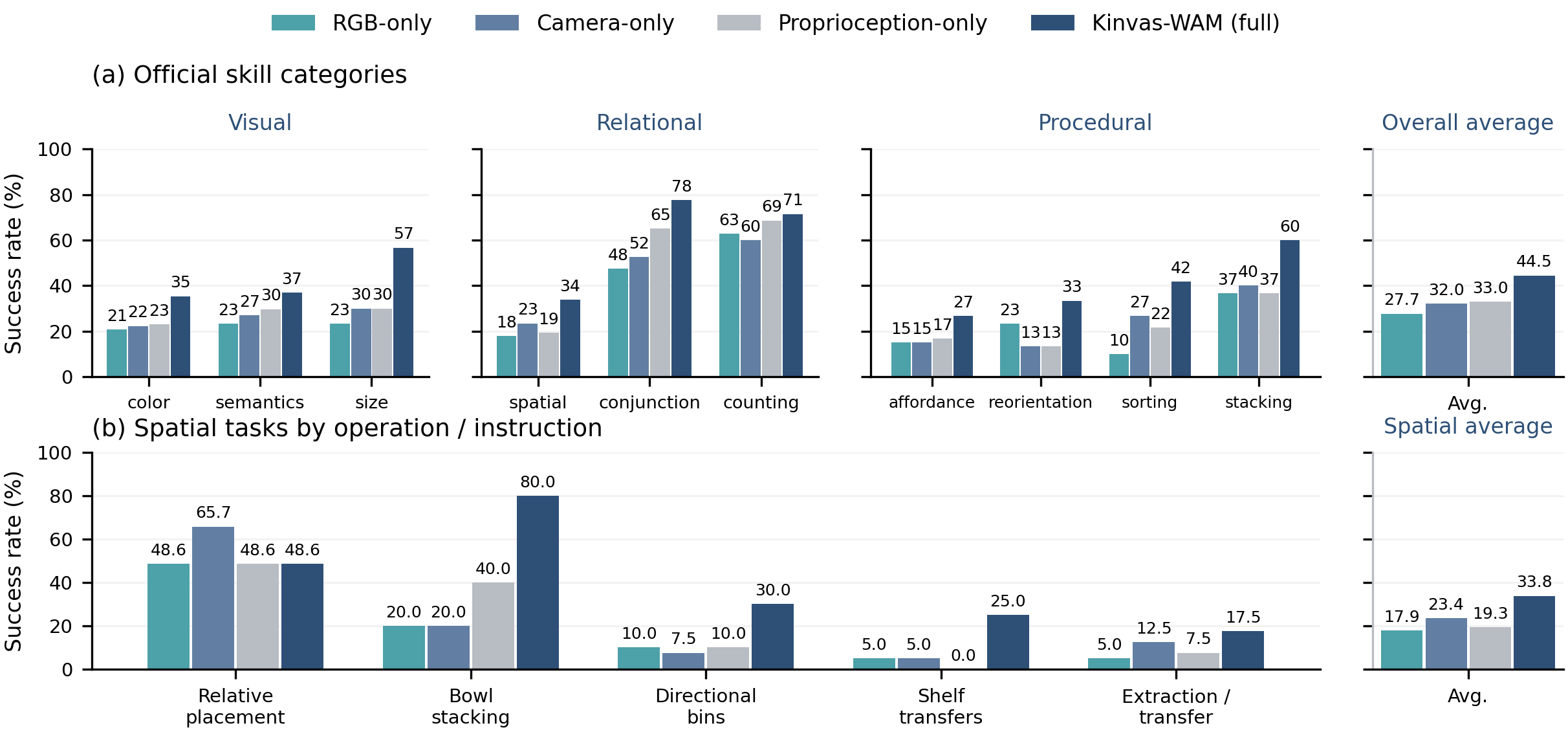}
    \caption{\textbf{Component ablation by RoboLab category.} The full canvas has the highest success rate in every official category (a) and on four of the five spatial operations (b). It nearly doubles the spatial average over RGB-only, from 17.9\% to 33.8\%.}
    \label{fig:app_skill_ablation}
\end{figure*}

\vspace{0.5em}
\mypara{RoboLab Ablation by Category}
\Cref{fig:app_skill_ablation} disaggregates RoboLab-120 performance across official task categories and individual spatial operations. The full \Ourname{} model leads in every official category (Visual, Relational, and Procedural) and on four of the five spatial operations, nearly doubling the spatial-task average over RGB-only (33.8\% vs.\ 17.9\%). The largest improvements occur on tasks requiring precise 3D height and depth alignment (such as bowl stacking, shelf transfers, and directional bins), where uncalibrated 2D appearance struggles most.

\begin{figure*}[t]
    \centering
    \includegraphics[width=\textwidth]{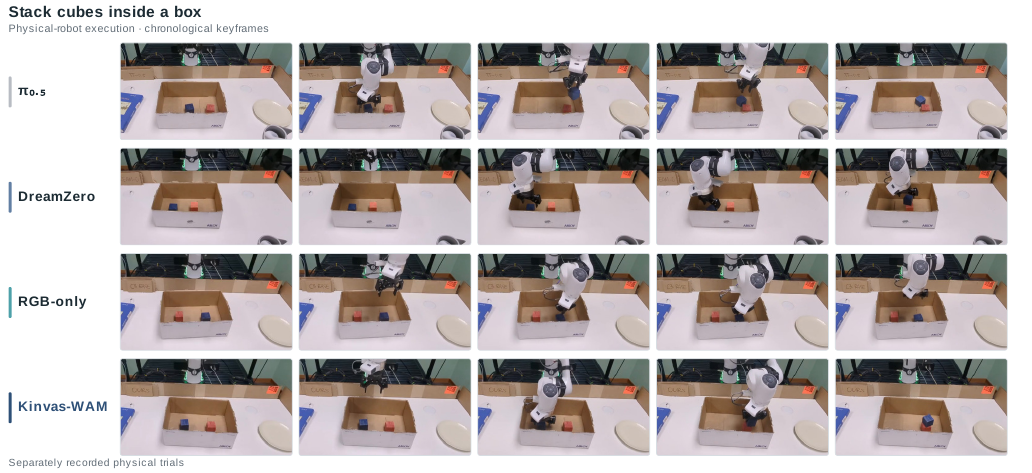}
    \caption{\textbf{Real-world rollouts: stack cubes inside a box.} Rows show $\pi_{0.5}$, DreamZero, RGB-only, and \Ourname{}, each as five keyframes from a separately recorded trial. The $\pi_{0.5}$ trial ends with the blue cube beside the red cube instead of on top of it.}
    \label{fig:app_realworld_cube}
\end{figure*}

\begin{figure*}[t]
    \centering
    \includegraphics[width=\textwidth]{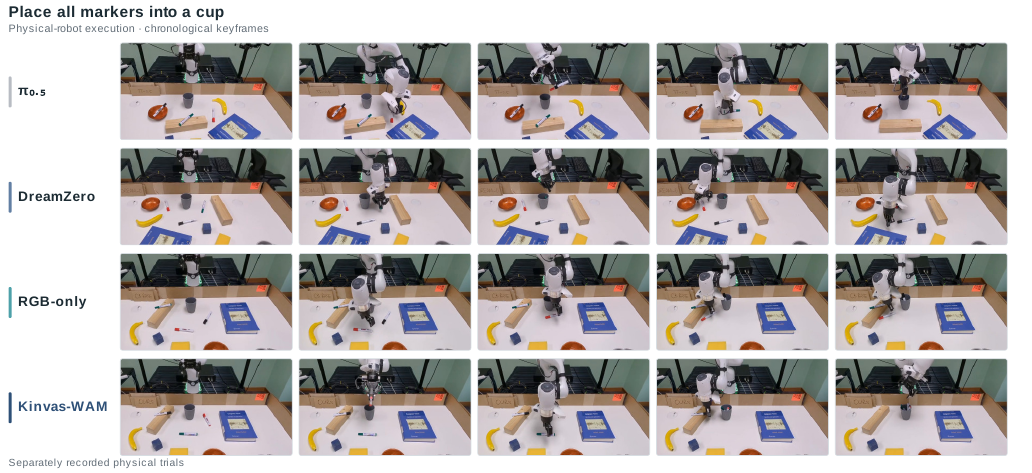}
    \caption{\textbf{Real-world rollouts: place all markers into a cup.} Rows show $\pi_{0.5}$, DreamZero, RGB-only, and \Ourname{}, each as five keyframes from a separately recorded trial.}
    \label{fig:app_realworld_markers}
\end{figure*}

\begin{figure*}[t]
    \centering
    \includegraphics[width=\textwidth]{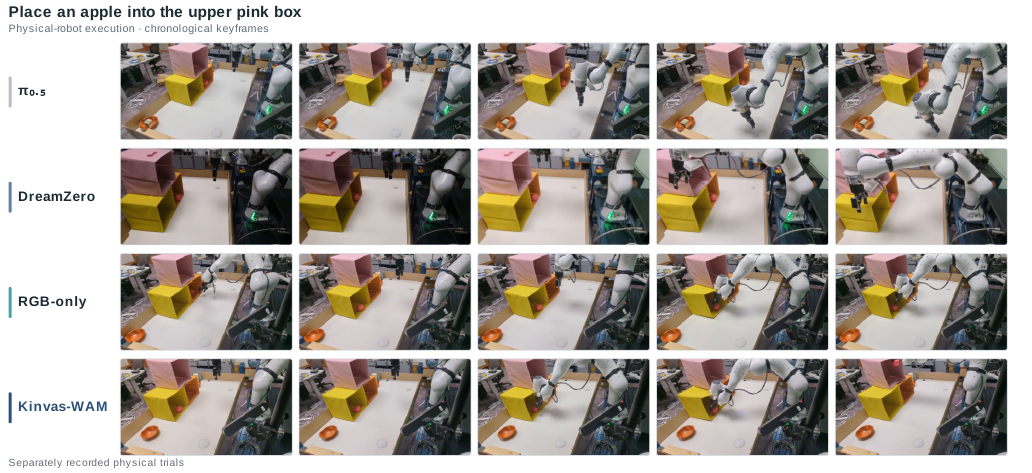}
    \caption{\textbf{Real-world rollouts: place an apple into the upper pink box.} Rows show $\pi_{0.5}$, DreamZero, RGB-only, and \Ourname{}, each as five keyframes from a separately recorded trial.}
    \label{fig:app_realworld_apple}
\end{figure*}

\vspace{0.5em}
\mypara{Real-world Rollouts}
\Cref{fig:app_realworld_cube,fig:app_realworld_markers,fig:app_realworld_apple} show physical-robot rollouts on three tasks, comparing \Ourname{} against its RGB-only baseline, DreamZero, and $\pi_{0.5}$. Each row is a separately recorded trial, shown as chronological keyframes.

\section{Implementation and Training Details}
\label{sec:app_impl}

\subsection{Calibration and Data Processing}
\label{sec:app_calibration}
\mypara{Cameras and calibration}
Each DROID episode has one wrist and two exterior cameras; intrinsics come from the recorded calibration, and we recover the exterior extrinsics with PointWorld~\cite{huang2026pointworld}, keeping the 34{,}198 episodes ($\approx$half of 65{,}609) where this succeeds. The wrist pose comes from forward kinematics and the calibrated end-effector-to-camera transform. All poses are in the robot base frame.

\mypara{Episode and window filtering}
\Ourname{} and the RGB-only baseline train on the same episodes. Each training window has a current frame and four future frames at stride eight; we drop windows whose horizon has a re-grasp but no clean grasp and repeat those containing a clean grasp onset.

\subsection{Canvas Encoding and Layout}
\label{sec:app_canvas_details}
\begin{figure}[t]
    \centering
    \includegraphics[width=\linewidth]{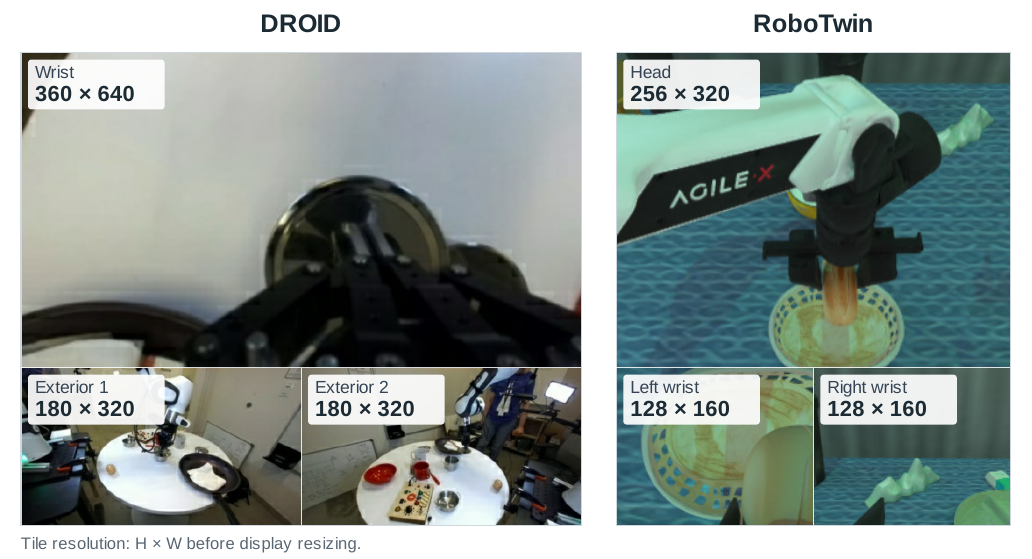}
    \caption{\textbf{Multi-view tile layout.} DROID places the wrist view above two exterior views (upsampled by two), and RoboTwin~2.0 places the head view above two wrist views. The kinematic canvas uses the same tiling, so each canvas token covers the same pixels as its RGB token.}
    \label{fig:app_canvas_layout}
\end{figure}

\mypara{Canvas encoding}
The canvas holds metric 3D coordinates in the robot base frame. We center them at a fixed workspace origin $\mathbf{c}=(0.478,-0.0356,0.1962)$\,m and squash each coordinate with $\tfrac{1}{2}\tanh(\cdot/s)+\tfrac{1}{2}$ ($s=0.8$) into the VAE range; background pixels take the fixed offset $\lambda=0.4$ of \Cref{eq:kinvas} in the main paper, so the sign separates robot surface from background while every pixel still encodes its ray. Rays are evaluated at the pixel center.

\mypara{Multi-View Layout}
The RGB observation and kinematic canvas share the multi-view tiling shown in \Cref{fig:app_canvas_layout} and are reflection-padded to $544\times736$ before encoding with the frozen VAE.

\mypara{Agent-centric foveation}
We foveate static views around the end-effector (defined $0.17$\,m past the wrist flange along the approach axis) with scale $\alpha=0.7$, extracting a $252\times448$ window from the $360\times640$ image. The crop is recomputed per frame without temporal smoothing and clamped to the image boundaries. Foveation replaces random-crop augmentation, and the kinematic canvas is rendered directly using the crop-adjusted intrinsics $K'_t$.

\subsection{Training and Inference Configuration}
\label{sec:app_config}
We apply color jitter (brightness 0.3, contrast 0.4, saturation 0.5, hue 0.08) exclusively to RGB observations, leaving the kinematic canvas unperturbed. The text instruction combines the task caption with a description of the camera layout, dropping the task caption with probability 0.1 during training. We initialize from Cosmos3-Nano, freeze the reasoner tower and video VAE, and re-initialize the action input and output projections with a $5\times$ learning rate. We evaluate power-schedule EMA weights ($\sigma_{\mathrm{rel}}=0.1$) and train on 32 H100 GPUs for about 2 days. Observation and action specifications, along with optimizer, batch, schedule, and token-dropout hyperparameters for DROID and RoboTwin~2.0, are listed in \Cref{tab:app_setup}.
\begin{table*}[ht]
    \centering
    \footnotesize
    \setlength{\tabcolsep}{4pt}
    \begin{tabular}{@{}lll@{}}
    \toprule
     & DROID & RoboTwin 2.0 \\
    \midrule
    \rowcolor{groupgray}
    \multicolumn{3}{@{}l}{\emph{Observation and action}} \\
    Embodiment & Franka, single-arm & ALOHA-AgileX, dual-arm \\
    Cameras & wrist $+$ 2 exterior & head $+$ 2 wrist \\
    Video tile ($H{\times}W$) & $540{\times}640$ & $384{\times}320$ \\
    Video frames (current $+$ future) & $1 + 4$ & $1 + 4$ \\
    Frame stride / horizon & 8 / 32 steps & 8 / 32 steps \\
    Action (chunk $\times$ dim) & $32\times8$ & $32\times14$ \\
    State dimension & 8 & 14 \\
    Evaluation tasks & 120 / 10 / 5 & 50 \\
    \midrule
    \rowcolor{groupgray}
    \multicolumn{3}{@{}l}{\emph{Optimization}} \\
    Optimizer & FusedAdam & FusedAdam \\
    $(\beta_1,\beta_2)$ & $(0.9,\,0.99)$ & $(0.9,\,0.95)$ \\
    Peak learning rate & $8{\times}10^{-5}$ & $1{\times}10^{-4}$ \\
    LR schedule & linear to 0, no warmup & cosine, 5\% warmup \\
    Training iterations & 10k & 30k \\
    Global batch size & 2048 & 1024 \\
    Gradient accumulation & 2 & 2 \\
    Weight decay & 0.05 & 0.01 \\
    Gradient clip & 1.0 & 1.0 \\
    \midrule
    \rowcolor{groupgray}
    \multicolumn{3}{@{}l}{\emph{Objective and inference}} \\
    Shared token dropout $\rho$ & 0.3 & 0.3 \\
    Loss weights (RGB\,:\,canvas\,:\,action) & $1:1:1$ & $1:1:1$ \\
    Flow-matching steps & 4 & 10 \\
    \bottomrule
    \end{tabular}
    \caption{\textbf{Observation, action, and training setup.} The DROID action is 7 joint targets plus a gripper and the RoboTwin~2.0 action 12 joint targets plus two grippers; the DROID tile is padded to $544{\times}736$ for the VAE. Within each benchmark, \Ourname{} and the RGB-only baseline share these settings.}
    \label{tab:app_setup}
    \label{tab:app_obs_action}
    \label{tab:app_hyperparams}
\end{table*}

\section{Evaluation Protocols}
\label{sec:app_eval}

\subsection{Simulator Benchmark}
We evaluate on RoboLab-120 (120 tasks), REALM (10 tasks) and RoboTwin~2.0 (50 tasks). On RoboLab and REALM each policy predicts a 32-step chunk, executes it before replanning, and uses 4 flow-matching steps and CFG~3.0 on the EMA weights; the simulator supplies per-step camera poses for the canvas, and REALM uses its default perturbation setting. On RoboTwin~2.0 we train each model for 30k steps under the official protocol, render only the grippers, and use 10 flow-matching steps without classifier-free guidance.

\mypara{Random exterior cameras}
We study four RoboLab-120 tasks in which both exterior cameras are re-placed every episode, drawn on a sphere of radius 0.96\,m about the workspace center $(0.50,0,0.03)$\,m at azimuth 30 to 150$^\circ$ (left) or $-150$ to $-30^\circ$ (right) and elevation 25 to 60$^\circ$ (uniform in $\sin$), aimed at the center. By contrast the default cameras are fixed at azimuth $\pm128^\circ$ and elevation 41$^\circ$, so the random draws span a wide band around them. Per task and model we run 15 default-camera and 60 random-camera episodes, with both models seeing the same draws. 

\subsection{Real-world Benchmark}
\label{sec:app_realworld_serving}
We evaluate on a Franka Research~3 arm with a Robotiq gripper and three cameras (one wrist, two exterior), following the DROID setup of \Cref{sec:real-world} in the main paper. The exterior cameras are calibrated once and the wrist pose comes from forward kinematics; \Ourname{} renders the conditioning canvas on the server, and the RGB-only baseline receives no canvas. Across the five tasks we run 27 trials per method with matched initial conditions and an evaluator blinded to the policy, comparing \Ourname{}, its RGB-only baseline, DreamZero and $\pi_{0.5}$. Each policy predicts a 32-step action chunk and executes the first 16 before replanning, under joint impedance control at 15\,Hz.

\mypara{Inference time}
Each policy call conditions on a single observation and predicts one 32-step action chunk; we report the time of this call. On one NVIDIA A100 80\,GB GPU in bfloat16, \Ourname{} runs at 0.78\,s per call at 4 flow-matching steps and CFG~1.0, about $4\times$ faster than the official Cosmos3-Nano-Policy-DROID checkpoint, which takes 3.06\,s at its native 4 steps and CFG~3.0 while decoding a stride-1 video on a separate GPU. Each number is the mean over recorded-observation calls after warmup.

\begin{figure*}[ht]
    \centering
    \includegraphics[width=\textwidth]{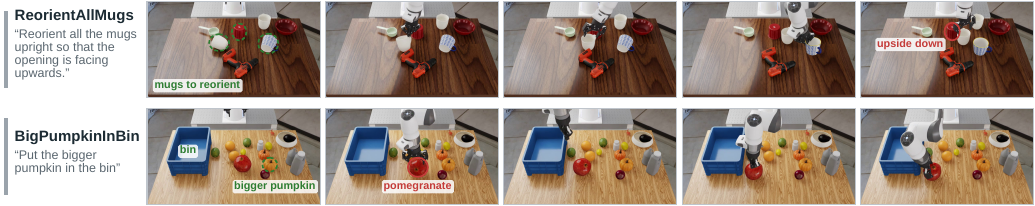}
    \caption{\textbf{Representative failures of \Ourname{}.} Frames from the recorded simulator camera; green rings mark the instruction's targets and red rings the failure. The policy leaves the upside-down mug untouched (top) and grasps the pomegranate instead of the bigger pumpkin (bottom).}
    \label{fig:app_failures}
\end{figure*}

\section{Limitations and Future Work}
\label{sec:app_failures_limits}

\subsection{Limitations}
\label{sec:app_limitations}
As a geometry-focused representation, the kinematic canvas naturally delineates a few boundaries that point toward promising future extensions. First, because the canvas captures camera and end-effector geometry rather than object identity or attributes, semantic grounding still rests on the vision--language backbone, concentrating our gains primarily on spatial operations. Semantic errors therefore remain: \Ourname{} grasps a pomegranate when asked for the bigger pumpkin, and leaves an upside-down mug untouched when asked to reorient all mugs (\Cref{fig:app_failures}). Second, generating the canvas depends on a known robot model and camera calibration; while calibration is a one-time step per camera, relaxing this dependency---for instance, via online extrinsic estimation---would unlock training data lacking reliable poses (currently excluding about half of DROID) and improve robustness to calibration drift at deployment. Third, representing the canvas as a parallel video stream doubles the visual token count compared to an RGB-only model; although a policy call still runs in 0.78\,s using four flow-matching steps (\Cref{sec:app_realworld_serving}), exploring token compression or lightweight spatial encoders could reduce computational overhead at higher resolutions and longer prediction horizons.

\subsection{Future Work}
\label{sec:app_future_work}
These design boundaries open up several promising directions for future work. Coupling the kinematic canvas with object-level grounding, such as signals from an open-vocabulary detector, could enrich semantic understanding beyond what the backbone captures alone. Developing online pose estimation or refinement techniques would also expand usable training data to uncalibrated trajectories and relax deployment calibration requirements. Lastly, merging the canvas directly into the RGB pathway, for example by fusing their latents before patchification, offers a path to retaining spatial precision while matching the token efficiency of a single-stream model.

\end{document}